\documentclass[10pt,twocolumn,letterpaper]{article}

\usepackage[pagenumbers]{cvpr} 

\definecolor{shenlong}{RGB}{150, 0, 255}

\usepackage{xspace}
\newcommand{\papername}{{PhyState}\xspace}
\usepackage[table]{xcolor}
\usepackage{makecell}
\definecolor{navyblue}{RGB}{0,0,128}
\newcommand{\para}[1]{\vspace{1mm}\noindent\textbf{#1}\hspace{0.5em}\ignorespaces}
\newcommand{\nl}[1]{\noindent\textbf{#1}}
\usepackage{wrapfig}


\definecolor{cvprblue}{rgb}{0.21,0.49,0.74}
\usepackage[pagebackref,breaklinks,colorlinks,allcolors=cvprblue]{hyperref}

\def\confName{CVPR}
\def\confYear{2027}

\title{\papername: From RGB to Physics-Grounded 4D Latent World Models}

\author{%
Yuqun Wu$^{1,2}$ \quad
Vikram Voleti$^{1}$ \quad
Mallikarjun Byrasandra Ramalinga Reddy$^{1}$ \quad
Henry Che$^{2}$ \\
Wei Cao$^{1,2}$ \quad
Derek Hoiem$^{2}$ \quad
Shenlong Wang$^{2}$ \quad
Shimon Vainer$^{1}$ \quad
Mark Boss$^{1}$ \\[0.5em]
$^{1}$Stability AI \qquad
$^{2}$University of Illinois Urbana-Champaign 
}

\begin{document}

\twocolumn[{%
\renewcommand\twocolumn[1][]{#1}%
\maketitle
\centering
\vspace{-3em}
\hspace{-2em}
\includegraphics[width=1.04\linewidth]{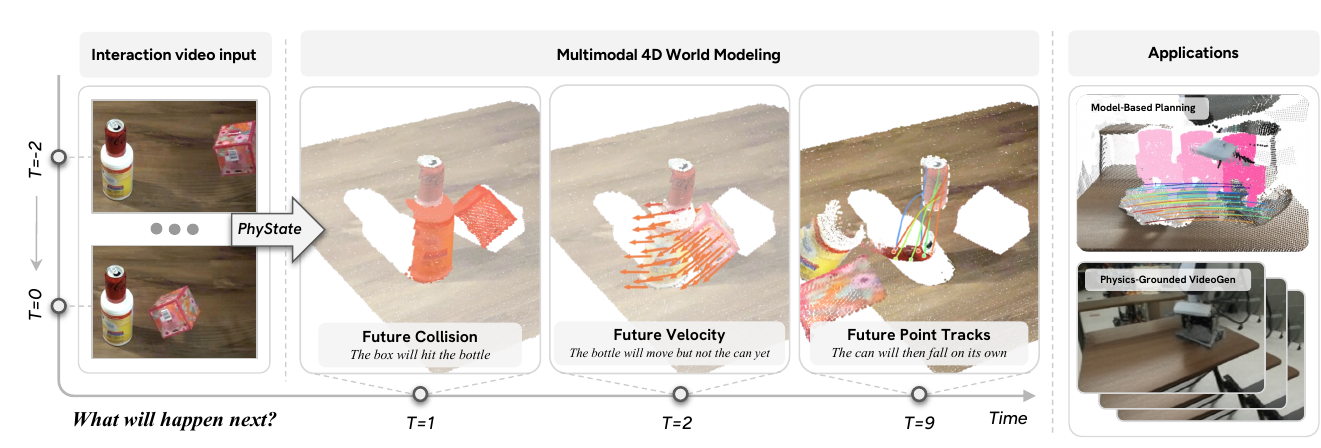}
\vspace{-2.em}
\captionof{figure}{\textbf{Physics-grounded future prediction from RGB.} Left: given a few video frames, our world model predicts future 3D point tracks, velocities, and collisions. Right: our approach predicts 3D motion conditioned on a robot action, enabling predictive control. Our geometrically and physically grounded world model also improves the physical plausibility of RGB video predictions.}
\label{fig:teaser_figure}
\vspace{1.5em}
}]

\begin{abstract}
We present PhyState, a world model that forecasts the physics-grounded 4D future from RGB. Instead of predicting pixels, PhyState predicts where things will be in 3D, how fast they move, and when they collide. Our key idea is to construct a compact latent space from a pretrained visual encoder for 4D perception and roll it forward to generate diverse futures. From the predicted latents, we decode future 3D point tracks, velocities, and collisions with a 4D perception model.
A good latent must both perceive and forecast well. We test five pretrained encoders, frozen and finetuned, on synthetic and real robot data. We find that good perception does not imply good forecasting, and that 4D supervision, not RGB reconstruction, makes a better latent.
From a single RGB frame, PhyState matches PointWorld-L, which takes 3D points as input, on 3D point prediction. It also beats a video generation baseline on real-world rope manipulation with model-predictive control. Project page: \href{https://phystate.github.io/}{https://phystate.github.io/}.
\end{abstract}

\vspace{-.8em}
\section{Introduction}
\label{sec:intro}

What should a world model predict? Most world models predict pixels~\cite{nvidia2026cosmos3}. We argue that a truly useful world model should tell us where things will be in 3D, how fast they move, and how they interact (Fig.~\ref{fig:teaser_figure}). Its future should also remain physically consistent: objects keep their shape and stay distinct.

Existing methods fall short.
Video world models look realistic, but they have no 3D state and do not guarantee physical consistency because they build on a latent space optimized for video synthesis. 
Recent work repurposes video generators for 4D~\cite{liu2026beyond}, but still relies on predicted video latents.
3D world models such as PointWorld~\cite{PointWorld, zhu2026more} take 3D points in and give 3D points out. They cannot predict from a video.
4D perception models such as D4RT~\cite{zhang2026d4rt, luo20264rc} take a video in and give 4D out, which is close to what we want. But they perceive the present, not the future.

We close this gap. Our key idea is to construct a compact latent space for 4D perception on top of a pretrained visual encoder, and roll it forward to generate diverse futures. From the predicted latents, we decode future 3D point tracks, velocities, and collisions with a 4D decoder~\cite{zhang2026d4rt}.
\emph{What makes a good latent space?} We argue it must do two things. It must \textbf{perceive} well: it should encode rich geometry and physics from the observed video. It must also \textbf{forecast} well: a generative model should be able to use that latent to roll the scene forward. One does not imply the other.
Which encoder produces latents that are easy to forecast is an open question, so we test five pretrained encoders~\cite{simeoni2025dinov3, murlabadia2026vjepa2_1, wan2025wan, wang2026vggtomega, zhang2026d4rt}, frozen and finetuned, on contact-rich Kubric scenes and real robot data. 
Two findings stand out.
First, \textit{good perception does not imply good forecasting.} Latents that encode the present equally well can forecast very differently. Temporally consistent features forecast better.
Second, \textit{physics, not pixels, makes a better latent.} 4D supervision improves the latent, while RGB supervision does not. Video-generator latents reconstruct frames best, yet they forecast physics worst.


Guided by these findings, we build \textbf{PhyState} on 4D-finetuned DINOv3.
On Kubric, it outperforms a same-size video world model (which generates RGB video and extracts 4D with a perception model) across all physical metrics, and matches or surpasses the finetuned, over $10\times$ larger Cosmos-Edge~\cite{nvidia2026cosmos3} on object physical consistency.
On real robot data, from a single RGB frame, it outperforms the video generation baseline and matches PointWorld-L on 3D point prediction, even though PointWorld-L takes 3D points as input.
For model-predictive control, it also beats the video world model on real-world rope manipulation.


In summary, our contributions are:
\begin{itemize}
    \item PhyState, a world model that forecasts physics-grounded 4D futures directly from RGB by generating in the latent space of pretrained encoders.
    \item An investigation of what makes good latents for a 4D world model across five encoders, frozen and finetuned.
    \item Applications to real-world robotics, where physical perception and forecasting are critical.
\end{itemize}
\section{Related Work}
\label{sec:related_work}

\subsection{Video World Models}
Video generation models~\cite{wan2025wan,yang2025cogvideox,blattmann2023stable,brooks2024video} are increasingly used as world models: conditioned on actions or camera motion, they roll out future frames for simulation, planning, and policy evaluation~\cite{bruce2024genie,yang2023learning,agarwal2025cosmos, nvidia2026cosmos3,ren2025gen3c}.
Physical quantities are then typically obtained by perceiving the generated video with a separate reconstruction or tracking model.
Another line of work~\cite{physgen,physgen3d,wonderplay,perceptionwonder}
uses physics simulators to guide frame generation.
Other methods instead generate depth or point maps jointly with RGB or align video features with 3D representations~\cite{zhang2025world,zhu2025aether,zhen2025tesseract,wu2026geometry}.
Most related to ours are two concurrent works. VPM~\cite{jeon2026learning} extends a pretrained video world model to jointly forecast multi-view videos and the 3D trajectories of persistent scene points, and shows that point supervision improves both video fidelity and 3D motion accuracy.
Beyond Pixels~\cite{liu2026beyond} maps the final denoised VAE latents of a video model directly into a pretrained 4D decoder, bypassing RGB.
We share the goal of reading 4D quantities directly from predicted states and are complementary to these directions: rather than fixing the latent space of a pretrained video generator conditioned on text instructions, we study which latent state best supports physical forecasting under low-level controls, and additionally read out velocities and collisions.

\subsection{Latent Spaces for World Models}
In latent diffusion, an autoencoder that reconstructs better color images does not necessarily support a better generative model~\cite{yao2025reconstruction,Skorokhodov2025ImprovingTD}, which has motivated aligning the latent space with pretrained representations or diffusing directly in the feature space of a pretrained encoder~\cite{yu2024representation,zheng2025rae,singh2026raev2,chen2026aligning}.
Singh~\etal~\cite{singh2025matters} further show that the spatial structure of a representation, rather than its global semantic accuracy, drives generation quality.
World models have followed a similar shift: predicting in the feature space of self-supervised image or video encoders enables planning without pixel reconstruction~\cite{zhou2024dino,assran2025vjepa2, murlabadia2026vjepa2_1,baldassarre2025back}, and features of geometric foundation models provide a view-consistent latent space for multi-view generation~\cite{jang2026repurposing}.
MIRA~\cite{MIRA}, whose codec and factorized architecture we adopt, builds a real-time multiplayer world model on frozen DINOv3 features and finds that the pretrained latent space does not improve reconstruction but keeps long rollouts from drifting.
Jha~\etal~\cite{jha2026reconstruction} compare reconstruction and semantic encoders for action-conditioned robotic world models that predict future RGB frames, showing that visual fidelity alone is insufficient and that semantic latents perform better for planning and policy evaluation.
Building on these insights, we study latent states for world models that predict 4D physical quantities: we evaluate each state by the 3D point tracks, velocities, collisions, and object integrity decoded from its rollouts, compare decoding observed frames against decoding rollouts, and test whether 4D supervision of the encoder improves the state.



\begin{figure*}[t]
\centering
\includegraphics[width=\textwidth]{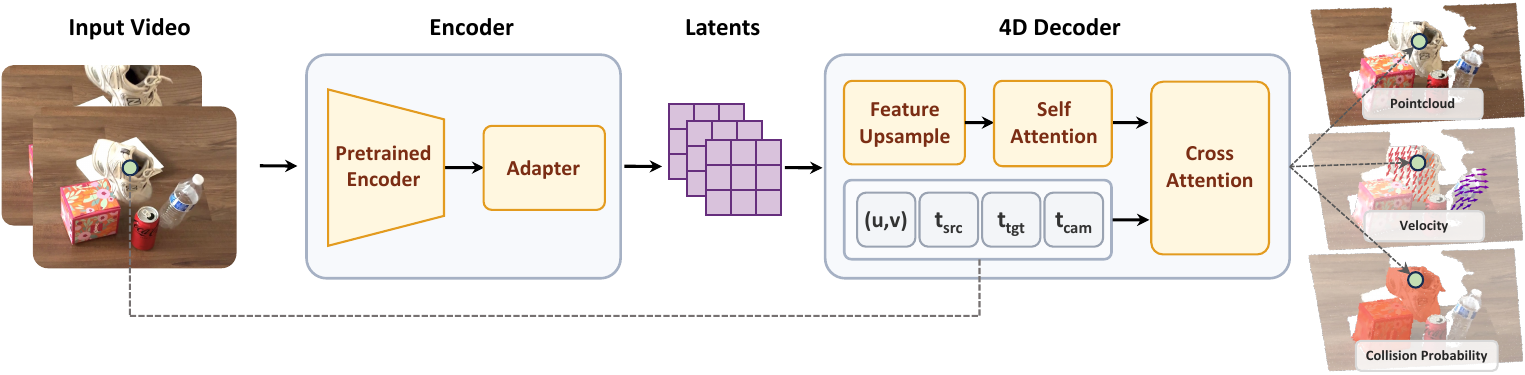}
\vspace{-1.5em}
\caption{\textbf{Tokenizer architecture.}
A pretrained encoder followed by a channel bottleneck (adapter) maps each frame to a compact latent, which serves as the world-model state.
Following D4RT~\cite{zhang2026d4rt}, the decoder projects the latents back to features, aggregates them with self-attention, and answers each query by cross-attention.
A query specifies a pixel $(u,v)$ in frame $t_\text{src}$ and asks for its 3D position, velocity, and collision at time $t_\text{tgt}$, in the camera of frame $t_\text{cam}$.
The same decoder is applied to latents predicted by the dynamics model. 
}
\vspace{-.8em}
\label{fig:tokenizer}
\end{figure*}

\section{Method}
\label{sec:method}

We aim to predict future 3D point trajectories, velocities, and collision events.

\noindent
\textbf{Task Definition.}
Given $K$ context frames $I_{1:K}$ and optional low-level controls $a_{1:T}$ (camera motion or robot actions) over a horizon of $T \geq K$ frames, our goal is to answer physical queries about the scene at any time in the horizon: where a point is, how it is moving, and whether it will have a collision with other surfaces.

\noindent
\textbf{Query Parameterization.}
We instantiate these queries following D4RT~\cite{zhang2026d4rt}. A query $q = (u, v, t_\text{src}, t_\text{tgt}, t_\text{cam})$ refers to the point observed at pixel $(u, v)$ in frame $t_\text{src}$ and asks for its state at time $t_\text{tgt}$, expressed in the camera of frame $t_\text{cam}$. 
Beyond the 3D position $\mathbf{X}$, 2D projection $\mathbf{x}$, and visibility predicted by D4RT, we also predict the point's 3D velocity ${\mathbf{V}}$ and collision label $C$ indicating whether it will have a collision in the following interval. Because queries are independent, the same representation supports predictions across arbitrary time pairs.

\noindent
\textbf{Overall Approach.}
We forecast the scene in a latent space and decode physical quantities from all latents. This gives two components. A \emph{tokenizer} encodes each frame into a compact latent state built on pretrained visual representations, and decodes that state into physical predictions (\cref{sec:method_tokenizer}). A \emph{dynamics model} forecasts future latent states from past ones with conditions (\cref{sec:method_wm}).
Since physical quantities are decoded by the tokenizer, the dynamics model is trained only to forecast latents, and the same decoder answers queries on both observed and predicted frames.

\subsection{Tokenizer}
\label{sec:method_tokenizer}

The tokenizer contains a pretrained visual encoder, a channel bottleneck, and a 4D query decoder.

\para{Encoder.}
A pretrained encoder $E$ maps each frame to a feature grid $F_t=E(I_{\le t})\in\mathbb{R}^{h\times w\times C}$, with $h=w=16$ for $256\times256$ input.
$F_t$ depends on $I_t$ only for image encoders, and on $I_{1:t}$ for video encoders with block-causal attention to avoid leaking future frames into context latents. 
For encoders that compress time (V-JEPA~2.1, OpenD4RT, and Wan2.2 VAE), we repeat each frame by the encoder's temporal compression factor, so that every encoder produces exactly one latent per original frame and all representations are compared on the same spatio-temporal grid.

\para{Latent state.}
Following MIRA~\cite{MIRA}, we compress the token feature dimension to obtain the target latent $z$ of the dynamics model:
\begin{equation}
  z_t = W_\downarrow\,(F_t-\mu),\qquad \hat F_t = W_\uparrow\, z_t+\mu,
  \label{eq:bottleneck}
\end{equation}
with $z_t\in\mathbb{R}^{h\times w\times d}$ and $d=32$.
We initialize $W_\downarrow,W_\uparrow$ with the top-$d$ principal components of the encoder's features.

\para{4D query decoder.}
Following D4RT~\cite{zhang2026d4rt}, the decoder consists of a transformer that aggregates features $\hat F_{1:T}$ into a set of scene tokens, and a query head that decodes each query independently by cross-attending to these tokens.
The transformer has 10 layers, initialized from the last 10 blocks of a pretrained OpenD4RT~\cite{OpenD4RT} encoder.
A query is embedded from Fourier features of $(u,v)$, learned embeddings of $(t_\text{src},t_\text{tgt},t_\text{cam})$, and the feature $\hat F_{t_\text{src}}(u,v)$ bilinearly interpolated at the query coordinate.
Besides D4RT's heads for $\mathbf{X}$, $\mathbf{x}$, and visibility, we add two physical heads.
The velocity head predicts the instantaneous 3D velocity $\mathbf{V}$ of the point at $t_\text{tgt}$.
The collision head predicts $C$ as the probability that the object containing the point collides within the interval following $t_\text{tgt}$.

\para{Training.}
The tokenizer is trained with
\begin{equation}
  \mathcal{L}_\text{tok}=\mathcal{L}_\text{4D}+\lambda_v\,\mathcal{L}_\text{vel}+\lambda_c\,\mathcal{L}_\text{col}+\lambda_\text{feat}\,\mathcal{L}_\text{feat},
  \label{eq:tok_loss}
\end{equation}
where $\mathcal{L}_\text{4D}$ is the D4RT objective (scale-normalized 3D, 2D, visibility, displacement, normal, and confidence terms), $\mathcal{L}_\text{vel}$ is an L1 loss on velocity normalized with the same 3D scale, and $\mathcal{L}_\text{col}$ is a binary cross-entropy.
We train the tokenizer in two regimes for two purposes: comparing pretrained encoders under controlled conditions, and testing whether adapting the latent space to 4D physical decoding affects how well the dynamics model can forecast it.
In the \emph{frozen} regime, $E$ and the bottleneck stay fixed and only the decoder is trained ($\lambda_\text{feat}=0$).
The latent $z$ is then a fixed function of the pretrained encoder, so encoders can be compared directly.
In the \emph{finetuned} regime, the encoder and bottleneck are trained end-to-end, so the latent itself adapts to the 4D and physical objectives.
$\mathcal{L}_\text{feat}=1-\cos(\hat F_t,F^\text{ref}_t)$ keeps the encoder close to its pretrained representation following MIRA~\cite{MIRA}.

\para{RGB decoder.}
We separately train an RGB decoder from $\hat F_t$ to pixels, initialized with the ViT-XL decoder of RAE~\cite{zheng2025rae,singh2026raev2}, as finetuning the encoder together with an RGB loss degrades performance~(Tab.~\ref{tab:supervision_ablation}). 

\subsection{Dynamics Model}
\label{sec:method_wm}

The dynamics model predicts future latent states $z_{K+1:T}$ from the context latents $z_{1:K}$ and the controls $a_{1:T}$.
Because the future is uncertain given the context, we model it generatively rather than regressing a single outcome.
We first describe the model in the camera-controlled setting used on Kubric, and then the changes for robot manipulation.

\para{Flow matching.}
We train the dynamics model as a conditional flow-matching model~\cite{lipman2023flow,liu2023rectified}.
For a clean latent $z_t$, noise $\epsilon\sim\mathcal{N}(0,I)$, and a noise level $\tau_t\in[0,1]$ (distinct from frame time $t$), the noisy latent is $z_t^{\tau}=(1-\tau_t)\,z_t+\tau_t\,\epsilon$, and the network regresses the flow $\epsilon-z_t$:
\begin{equation}
  \mathcal{L}_\text{FM}=\mathbb{E}_{z,\epsilon,\tau}
  \big\|f_\theta(z^{\tau},\tau,\mathbf{y})_t-(\epsilon-z_t)\big\|_2^2,
  \label{eq:fm}
\end{equation}
where $\mathbf{y}$ denotes the conditioning.



\para{Architecture.}
The world model $f_\theta$ is a diffusion transformer~\cite{peebles2023dit} operating on the latent sequence $z_{1:T}$, where each frame contributes $16\times16$ tokens of dimension $d=32$.
Following MIRA~\cite{MIRA}, we use a factorized architecture whose blocks alternate spatial attention within a frame and causal temporal attention across frames, with 3D rotary position embeddings and 8 register tokens per frame.

\para{Training.}
We train with \cref{eq:fm} under diffusion forcing~\cite{chen2024diffusionforcing} to avoid distribution drift between training and inference. Every frame receives its own noise level $\tau_t\sim\mathcal{U}(0,1)$, and block-causal attention lets frame $t$ attend only to frames $\le t$.
In addition, the clean latent of the previous frame $z_{t-1}$ is projected and added to the tokens of frame $t$~\cite{alonso2024diffusion, valevski2025diffusion, MIRA}, giving the model direct access to the most recent state.
The camera control (relative camera pose between consecutive frames) enters as a global signal, combined through adaptive layer normalization together with the noise level. 
Unless stated otherwise, PhyState uses a DINOv3 encoder finetuned with $\mathcal{L}_\text{tok}$, and \cref{sec:exp_kubric} compares the alternatives.

\para{Inference.}
Given $K$ context latents $z_{1:K}$, we roll out future latents autoregressively: each new frame is denoised from pure noise while conditioning on a sliding window of the most recent frames (at most 6 in our experiments), whether observed or previously generated.
Physical quantities are obtained by decoding the predicted latents with the tokenizer's query decoder, exactly as for observed frames.


\para{Adaptation to robot manipulation.}
Following PointWorld~\cite{PointWorld}, we use the gripper's motion as the control, making it independent of the robot embodiment, and make two changes to the setup above.
First, since gripper motion is spatially localized rather than global like camera motion, we render it as pixel-aligned hint maps and inject them through a ControlNet~\cite{zhang2023controlnet}.
We sample 500 gripper-surface points by forward kinematics and rasterize their projections into one map per frame, storing occupancy, depth, image-space and depth motion to the previous and next frames, gripper opening, and surface normal.
The ControlNet, a trainable copy of the first 6 transformer blocks, takes the hint maps as additive input, and its outputs are added to the base model through zero-initialized linear layers.
Second, since the full trajectory is known in advance, we generate all future frames jointly with bidirectional temporal attention, conditioned on the clean first frame.
\providecommand{\chg}[1]{{\color{blue}#1}}

\section{Experiments}
\label{sec:experiments}

Our experiments answer two questions:
(1) Does PhyState outperform video world models?
(2) What makes a good latent for a 4D world model?
We investigate both on Kubric (\cref{sec:exp_kubric}), where the simulator provides exact 3D tracks, velocities, collisions, and object geometry, and on real robot data (\cref{sec:exp_pointworld}) via 3D point prediction on PointWorld-DROID and real-world rope manipulation with MPC.
Please see the website for additional results, \eg, 4D visualizations of the real-world demo, Kubric, and DROID, and rope manipulation videos.
\subsection{Physical Prediction on Kubric}
\label{sec:exp_kubric}

\para{Data.}
We render 31k scenes similar to MOVi-F with Kubric~\cite{Kubric} (29.5k for training, 1,500 for validation).
Each scene has 24 frames at 12\,fps and $256\times256$ resolution.
The world model observes the first $K{=}4$ frames and predicts the remaining ones.
Objects are tossed onto the floor and collide with each other while the camera translates.
The simulator gives per-point 3D tracks, visibility, and instantaneous velocities, and we derive collision from impact events and closing velocity change.

\para{Metrics.}
All metrics are evaluated on moving objects and computed from the outputs of the 4D query decoder, except appearance, for which we report the FID~\cite{heusel2017gans} of frames from the RGB decoder.
Since rollouts can diverge sharply from the ground truth after a collision, we evaluate tracking, velocity, and acceleration up to each object's first collision, and collision prediction on that first collision.
Rigidity, merging, and appearance can be evaluated over the whole rollout, but since they degrade over time, we report rigidity and FID at frame 23 to emphasize long-horizon consistency.
The metrics are defined as follows:
\begin{itemize}[leftmargin=*,itemsep=1pt,topsep=2pt]
  \item \textbf{Track}: the fraction of 3D points within a set of distance thresholds of the ground truth (APD~\cite{koppula2024tapvid3d}).
    \item \textbf{Velocity}: the angular error ($^\circ$) of predicted velocities and the acceleration error relative to gravity (m/s$^2$), from finite differences of predicted velocities.
    \item \textbf{Collision}: the percentage of objects whose predicted first-collision frame error is within one frame (83\,ms).
    \item \textbf{Rigid}: the percentage of objects for which at least 90\% of points lie within 10\% of the object's size from its last-context-frame shape with the best-fit rigid transformation.
  \item \textbf{Merge}: the fraction of colliding object pairs whose predicted points deeply and persistently interpenetrate.
\end{itemize}
Full definitions are in Sec.~\ref{sec:supp_kubric_metrics}.

\begin{table}[t]
\centering
\caption{\textbf{Comparison with video world models on Kubric} (world-model rollout). Video-latent: our 314M dynamics model on frozen Wan2.2 VAE latents. $^{\dagger}$Cosmos-Edge: a 4B-parameter video model finetuned on Kubric that generates all frames jointly given all future camera poses. \textbf{Bold}: better of the two same-size models. All gaps exceed $2.5\times$ the std over 3 seeds.}
\footnotesize
\setlength{\tabcolsep}{2pt}
\newcommand{\gc}[1]{\textcolor{black!40}{#1}}
\resizebox{\columnwidth}{!}{%
\begin{tabular}{l ccccccc}
\toprule
& Track. & \multicolumn{2}{c}{Velocity} & Coll. & \multicolumn{2}{c}{Integrity} & RGB \\
\cmidrule(lr){2-2}\cmidrule(lr){3-4}\cmidrule(lr){5-5}\cmidrule(lr){6-7}\cmidrule(lr){8-8}
Method & APD$\uparrow$ & Dir.$\downarrow$ & $|\mathbf{a}{-}\mathbf{g}|\downarrow$ & ${\pm}1$\,\%$\uparrow$ & Rig.$_{23}\uparrow$ & Mrg.\,\%$\downarrow$ & FID$_{23}\downarrow$ \\
\midrule
Video-latent & 43.5 & 13.9 & 3.04 & 70.4 & 45.3 & 2.96 & 90.4 \\
PhyState (Ours)     & \textbf{47.2} & \textbf{13.0} & \textbf{2.56} & \textbf{72.2} & \textbf{58.4} & \textbf{1.64} & \textbf{69.2} \\
\midrule
\gc{Cosmos-Edge$^{\dagger}$} & \gc{53.7} & \gc{9.1} & \gc{1.95} & \gc{81.0} & \gc{58.2} & \gc{2.19} & \gc{58.1} \\
\bottomrule
\end{tabular}}
\label{tab:kubric_compare}
\end{table}

\begin{figure*}[h]
\centering
\includegraphics[width=1.\textwidth]{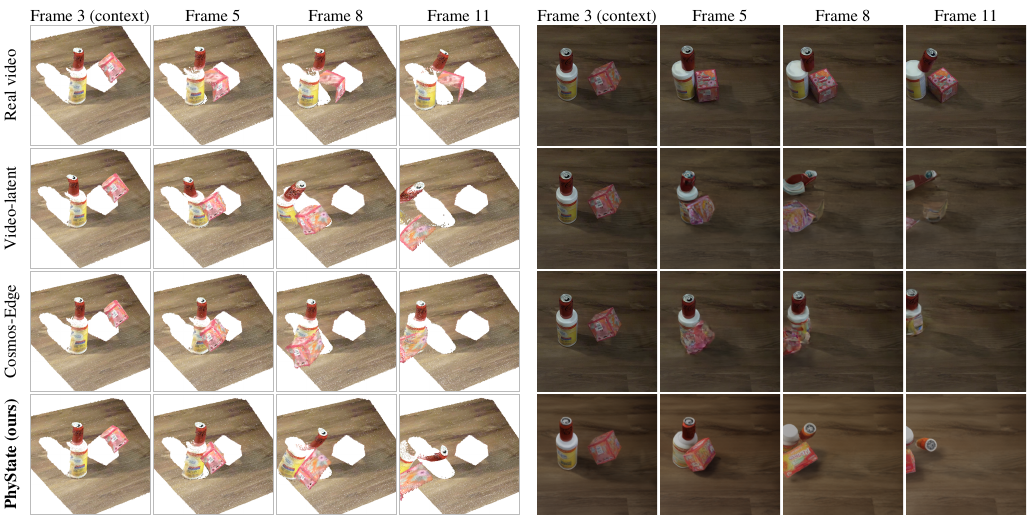}
\vspace{-1.5em}
\caption{\textbf{Real-world demo comparison.}
Left: Point clouds tracked from Frame 3. Right: RGB predictions.
PhyState predicts the future events accurately and produces cleaner RGB renderings than the video world models.
Both video world models collapse in RGB after the collision, causing their 4D read-outs from the perception model to fail as well.}
\label{fig:real_world_demo}
\vspace{-.5em}
\end{figure*}

\para{Comparison with video world models.}
\cref{tab:kubric_compare} compares PhyState, our world model on 4D-finetuned DINOv3, with two video world models.
The \emph{video-latent baseline} trains the same dynamics model on frozen Wan2.2 VAE latents, isolating the choice of latent.
Cosmos-Edge is a much larger pretrained video model finetuned on Kubric.
Video models predict RGB frames, so throughout the paper we read their physics from the decoded frames with our best finetuned tokenizer on that dataset (OpenD4RT on Kubric, DINOv3 on DROID).
For the VAE latents, this is also more accurate than decoding them directly with our 4D query decoder (Tab.~\ref{tab:readout}).
With the same dynamics model and data, PhyState improves on the video-latent baseline on every metric, most in object integrity and appearance.
Since only the latent differs, this gap comes from the VAE latent, which we analyze in the latent study below.
Cosmos-Edge, over $10\times$ larger (4B \vs 314M parameters) and generating all frames jointly, tracks more accurately and produces better frames, but its object integrity is no better: PhyState matches its rigidity and merges fewer objects. Fig.~\ref{fig:real_world_demo} shows a comparison on the real-world demo. Both the video-latent baseline and Cosmos-Edge fail to keep the box rigid or predict the subsequent events, and object appearance collapses after contact (similarly on Kubric; \cref{fig:supp_kubric_qual}).
In contrast, PhyState keeps the objects rigid, predicts the right sequence of events, and generates more coherent RGB frames, though with appearance drift due to the sim-to-real gap.

\begin{table*}[t]
\centering
\caption{\textbf{Latent study on Kubric}. Left: tokenizer performance on the real video; right: the world-model rollout, both with direct read-out. V-JEPA 2.1 (F) / (C): per-frame / causal; VGGT-$\Omega$ and OpenD4RT are block-causal. \textbf{Bold}: best within each block. $\pm$: sample standard deviation over 3 generation seeds.}
\footnotesize
\setlength{\tabcolsep}{3pt}
\newcommand{\gc}[1]{\textcolor{black!40}{#1}}
\newcommand{\sect}[1]{\rowcolor{navyblue!5}\multicolumn{15}{l}{\textit{#1}} \\}
\resizebox{\textwidth}{!}{%
\begin{tabular}{l ccccccc ccccccc}
\toprule
& \multicolumn{7}{c}{Tokenizer on the real video} & \multicolumn{7}{c}{World-model rollout} \\
\cmidrule(lr){2-8}\cmidrule(lr){9-15}
& Tracking & \multicolumn{2}{c}{Velocity} & Collision & \multicolumn{2}{c}{Integrity} & RGB
& Tracking & \multicolumn{2}{c}{Velocity} & Collision & \multicolumn{2}{c}{Integrity} & RGB \\
\cmidrule(lr){2-2}\cmidrule(lr){3-4}\cmidrule(lr){5-5}\cmidrule(lr){6-7}\cmidrule(lr){8-8}
\cmidrule(lr){9-9}\cmidrule(lr){10-11}\cmidrule(lr){12-12}\cmidrule(lr){13-14}\cmidrule(lr){15-15}
Encoder & APD$\uparrow$ & Dir.$\downarrow$ & $|\mathbf{a}{-}\mathbf{g}|\downarrow$ & ${\pm}1$\,\%$\uparrow$ & Rig.$_{23}\uparrow$ & Mrg.\,\%$\downarrow$ & FID$_{23}\downarrow$
        & APD$\uparrow$ & Dir.$\downarrow$ & $|\mathbf{a}{-}\mathbf{g}|\downarrow$ & ${\pm}1$\,\%$\uparrow$ & Rig.$_{23}\uparrow$ & Mrg.\,\%$\downarrow$ & FID$_{23}\downarrow$ \\
\midrule
\sect{Frozen encoder}
DINOv3           & \textbf{57.3} & \textbf{6.7} & \textbf{1.44} & 92.3 & \textbf{52.0} & 0.93 & 44.8
                 & \textbf{39.8}$_{\pm 0.2}$ & 15.3$_{\pm 0.2}$ & 3.11$_{\pm 0.26}$ & 70.0$_{\pm 0.7}$ & \textbf{53.1}$_{\pm 0.8}$ & \textbf{1.86}$_{\pm 0.31}$ & \textbf{70.5}$_{\pm 0.2}$ \\
V-JEPA 2.1 (F)   & 54.8 & 7.6 & 1.69 & 92.0 & 50.2 & 0.99 & 44.4
                 & 37.3$_{\pm 0.2}$ & 16.4$_{\pm 0.3}$ & 3.19$_{\pm 0.12}$ & 70.3$_{\pm 1.0}$ & 51.6$_{\pm 0.2}$ & 2.63$_{\pm 0.25}$ & 74.7$_{\pm 0.4}$ \\
V-JEPA 2.1 (C)   & 56.6 & 7.1 & 1.62 & 91.9 & 50.8 & 1.07 & 46.1
                 & 39.6$_{\pm 0.1}$ & \textbf{14.9}$_{\pm 0.2}$ & 2.59$_{\pm 0.15}$ & \textbf{75.0}$_{\pm 0.9}$ & 48.3$_{\pm 0.1}$ & 2.08$_{\pm 0.16}$ & 74.6$_{\pm 0.1}$ \\
VGGT-$\Omega$             & 54.3 & 7.3 & 1.51 & \textbf{93.5} & 49.4 & \textbf{0.90} & 82.7
                 & 37.8$_{\pm 0.3}$ & 15.4$_{\pm 0.2}$ & \textbf{2.27}$_{\pm 0.22}$ & 72.2$_{\pm 0.3}$ & 44.5$_{\pm 0.2}$ & 2.36$_{\pm 0.29}$ & 101.4$_{\pm 0.2}$ \\
OpenD4RT         & 56.3 & 7.2 & 1.54 & 91.3 & 51.0 & 0.99 & 58.5
                 & 38.5$_{\pm 0.1}$ & 15.4$_{\pm 0.2}$ & 2.66$_{\pm 0.11}$ & 71.2$_{\pm 0.3}$ & 45.7$_{\pm 0.9}$ & 2.52$_{\pm 0.37}$ & 79.4$_{\pm 0.2}$ \\
Wan2.2 VAE       & 48.5 & 9.9 & 2.07 & 88.4 & 39.4 & 1.56 & \textbf{33.1}
                 & 36.3$_{\pm 0.1}$ & 17.0$_{\pm 0.2}$ & 3.26$_{\pm 0.05}$ & 69.1$_{\pm 0.8}$ & 34.7$_{\pm 0.1}$ & 3.29$_{\pm 0.07}$ & 90.4$_{\pm 0.4}$ \\
\midrule
\sect{Finetuned encoder}
DINOv3           & 66.0 & \textbf{5.3} & \textbf{1.18} & 92.4 & 61.0 & 0.79 & 43.1
                 & 47.2$_{\pm 0.1}$ & 13.0$_{\pm 0.1}$ & 2.56$_{\pm 0.08}$ & 72.2$_{\pm 0.4}$ & 58.4$_{\pm 0.6}$ & 1.64$_{\pm 0.13}$ & \textbf{69.2}$_{\pm 0.1}$ \\
V-JEPA 2.1 (F)   & 63.9 & 5.7 & 1.37 & 92.8 & 60.3 & 0.74 & 42.9
                 & 45.0$_{\pm 0.3}$ & 13.5$_{\pm 0.2}$ & 3.08$_{\pm 0.13}$ & 70.8$_{\pm 0.4}$ & \textbf{62.3}$_{\pm 0.8}$ & 2.11$_{\pm 0.29}$ & 72.3$_{\pm 0.3}$ \\
V-JEPA 2.1 (C)   & 66.1 & \textbf{5.3} & 1.30 & 93.9 & 62.7 & \textbf{0.60} & 45.9
                 & \textbf{47.8}$_{\pm 0.2}$ & \textbf{12.4}$_{\pm 0.2}$ & 2.14$_{\pm 0.08}$ & \textbf{77.9}$_{\pm 0.3}$ & 59.0$_{\pm 0.7}$ & 1.72$_{\pm 0.19}$ & 71.6$_{\pm 0.2}$ \\
VGGT-$\Omega$             & 66.0 & 5.4 & 1.27 & 95.1 & 63.1 & 0.77 & 97.4
                 & \textbf{47.8}$_{\pm 0.3}$ & 12.8$_{\pm 0.2}$ & \textbf{2.07}$_{\pm 0.08}$ & 74.4$_{\pm 0.5}$ & 60.4$_{\pm 0.1}$ & 1.83$_{\pm 0.20}$ & 120.2$_{\pm 0.6}$ \\
OpenD4RT         & \textbf{66.9} & \textbf{5.3} & 1.26 & \textbf{95.2} & \textbf{66.6} & 0.74 & 57.6
                 & 46.9$_{\pm 0.2}$ & 12.8$_{\pm 0.1}$ & 2.26$_{\pm 0.12}$ & 77.7$_{\pm 0.4}$ & 62.2$_{\pm 0.2}$ & \textbf{1.61}$_{\pm 0.20}$ & 80.2$_{\pm 0.3}$ \\
Wan2.2 VAE       & 56.4 & 7.5 & 1.69 & 93.0 & 48.6 & 1.12 & \textbf{37.0}
                 & 42.3$_{\pm 0.4}$ & 13.6$_{\pm 0.2}$ & 2.68$_{\pm 0.06}$ & 72.4$_{\pm 0.3}$ & 42.2$_{\pm 0.2}$ & 2.77$_{\pm 0.13}$ & 80.6$_{\pm 0.1}$ \\
\bottomrule
\end{tabular}}
\label{tab:main}
\end{table*}

\begin{figure*}[t]
\vspace{-1em}
\centering
\includegraphics[width=0.98\textwidth]{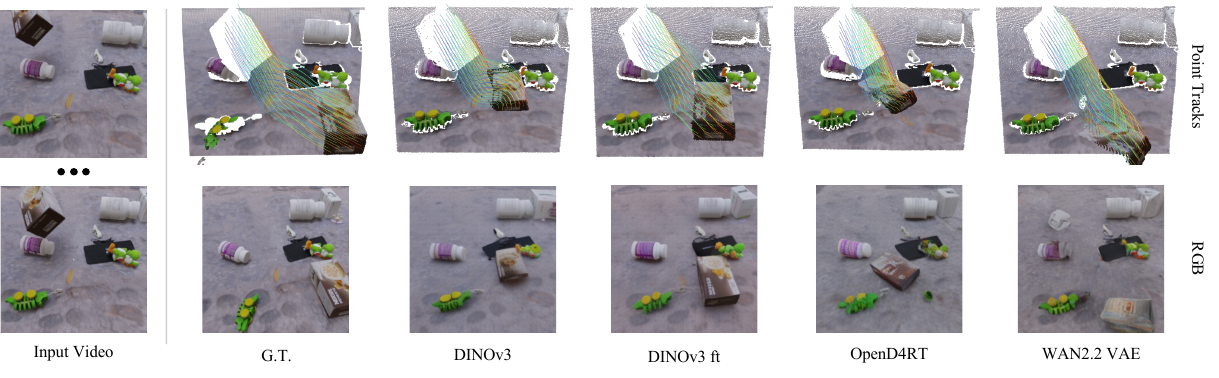}\hspace*{-1.8em}
\vspace{-1.2em}
\caption{\textbf{Qualitative comparison on Kubric.}
Predicted 3D point tracks (top) and decoded RGB (bottom) at frame 16 of 24.
DINOv3, OpenD4RT, and Wan2.2 VAE are frozen.
OpenD4RT predicts a less plausible trajectory, and the Wan2.2 VAE fails to preserve the object's shape and appearance.
Finetuning gives DINOv3 a better trajectory, shape, and appearance.
}
\vspace{-1.5em}
\label{fig:kubric_qual}
\end{figure*}

\para{Latent study.}
\cref{tab:main} evaluates the tokenizer on the real video and the world-model rollout for each of the five encoders, frozen and finetuned, all with direct read-out.
Among frozen encoders, DINOv3 performs best for future rollouts, leading in rigidity and appearance and tying V-JEPA 2.1 (C) in tracking.
With 4D finetuning on clean in-domain data, V-JEPA 2.1 and the geometry encoders match or surpass DINOv3 in rigidity, while DINOv3 keeps the best appearance.
Wan2.2 VAE latents have the best reconstruction FID but are the weakest state on most physical metrics, frozen or finetuned.
We build PhyState on the robust choice DINOv3, which also gives the best world model on robot data (\cref{tab:pointworld_latent}).
Fig.~\ref{fig:kubric_qual} shows a qualitative example with point tracks and predicted RGB.
Two findings stood out during development.

\nl{\emph{Good perception does not imply good forecasting.}}
\label{sec:patch_cons}
How well a state decodes the real video does not determine how well its rollouts behave, especially for metrics that evaluate the whole trajectory, \eg, object integrity and appearance.
Frozen DINOv3 and per-frame V-JEPA 2.1 retain their real-video rigidity in rollouts, whereas the other encoders lose 2.5--5.3 points. Wan2.2 VAE reconstructs frames best (FID 33.1), but its rollout FID is worse than that of most other encoders.
The same pattern holds on real robot data (\cref{sec:exp_pointworld}).
\textit{What makes a state forecast well?}
We hypothesize that a state is easier to predict when its patch features are consistent over time: when the same content has similar features across frames, the dynamics model can readily match it and learn how it moves.
\begin{figure}[h]
\centering
\includegraphics[width=0.47\textwidth]{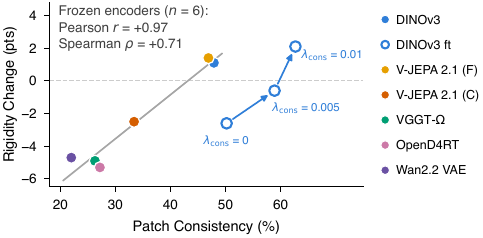}
\vspace{-1em}
\caption{\textbf{Patch consistency and rigidity change.}
x-axis: patch consistency, the top-1 patch matching accuracy across frames; y-axis: rigidity of the rollout minus that on the real video.
The two are strongly correlated among frozen encoders.
For DINOv3, standard 4D finetuning raises patch consistency only slightly and does not improve the rigidity change, whereas adding $\mathcal{L}_\text{cons}$ raises both.}
\label{fig:patch_acc_corr}
\vspace{-1.8em}
\end{figure}
To test this, we measure the \emph{patch consistency} of each state: the fraction of patches whose nearest neighbor by cosine similarity in a later frame is the patch they actually move to, averaged across frames.
Among the frozen encoders, where the state is fixed by the pretrained model, patch consistency closely follows how much rigidity is retained in the rollout (Fig.~\ref{fig:patch_acc_corr}; Pearson $r=0.97$, Spearman $\rho=0.71$, $n=6$).
The relation also holds across all 12 states of Tab.~\ref{tab:main} ($r=0.87$, $\rho=0.83$), shown in Fig.~\ref{fig:supp_patch_acc}.
Beyond correlation, we add a cross-entropy patch consistency loss $\mathcal{L}_\text{cons}$ to the DINOv3 finetuning at two weights (Tab.~\ref{tab:supervision_ablation}): patch consistency rises from 50.2 to 58.9 and 62.7 and the gaps between forecasting and perception improve from $-2.6$ to $-0.6$ and $+2.1$ points.
This suggests that patch-level temporal consistency contributes to how well a state preserves object physical consistency when rolled out.


\begin{table}[t]
\centering
\caption{\textbf{Supervision comparison for DINOv3 on Kubric}. RGB supervision improves reconstruction FID but worsens long-horizon rollout appearance, and RGB alone also worsens object integrity. Adding a patch consistency loss ($L_{\text{cons}}$) reduces the rigidity gap between rollout and real video prediction. Full metrics are in the supplementary. $\pm$: standard deviation of 3 generation seeds.}
\footnotesize
\setlength{\tabcolsep}{3pt}
\resizebox{\columnwidth}{!}{%
\begin{tabular}{l cccc cccc}
\toprule
& \multicolumn{4}{c}{Tokenizer on the real video} & \multicolumn{4}{c}{World-model rollout} \\
\cmidrule(lr){2-5}\cmidrule(lr){6-9}
Finetuning loss & APD$\uparrow$ & Rig.$\uparrow$ & Mrg.\,\%$\downarrow$ & FID$\downarrow$ & APD$\uparrow$ & Rig.$\uparrow$ & Mrg.\,\%$\downarrow$ & FID$\downarrow$ \\
\midrule
None (frozen)                                        & 57.3 & 52.0 & 0.93 & 44.8 & 39.8$_{\pm 0.2}$ & 53.1$_{\pm 0.8}$ & 1.86$_{\pm 0.31}$ & 70.5$_{\pm 0.2}$ \\
$\mathcal{L}_\text{tok}$                             & \textbf{66.0} & \textbf{61.0} & 0.79 & 43.1 & 47.2$_{\pm 0.1}$ & 58.4$_{\pm 0.6}$ & \textbf{1.64}$_{\pm 0.13}$ & \textbf{69.2}$_{\pm 0.1}$ \\
$\mathcal{L}_\text{tok}+\mathcal{L}_\text{RGB}$      & 66.0 & 59.7 & \textbf{0.77} & 37.5 & \textbf{47.3}$_{\pm 0.1}$ & 56.9$_{\pm 0.5}$ & 1.81$_{\pm 0.09}$ & 74.4$_{\pm 0.1}$ \\
$\mathcal{L}_\text{RGB}+\mathcal{L}_\text{feat}$     & 57.4 & 51.2 & 0.98 & \textbf{35.2} & 40.6$_{\pm 0.1}$ & 48.8$_{\pm 0.2}$ & 2.17$_{\pm 0.25}$ & 81.0$_{\pm 0.2}$ \\
\midrule
$\mathcal{L}_\text{tok}+\mathcal{L}_\text{cons}$$_{,\lambda{=}0.005}$ & \textbf{66.3} & \textbf{61.5} & \textbf{0.55} & 44.2 & \textbf{48.0}$_{\pm 0.1}$ & 60.9$_{\pm 0.5}$ & \textbf{1.64}$_{\pm 0.03}$ & \textbf{69.0}$_{\pm 0.1}$ \\
$\mathcal{L}_\text{tok}+\mathcal{L}_\text{cons}$$_{,\lambda{=}0.01}$  & 65.6 & 59.9 & 0.60 & 45.0 & 46.6$_{\pm 0.1}$ & \textbf{62.0}$_{\pm 0.9}$ & 1.67$_{\pm 0.12}$ & 69.8$_{\pm 0.1}$ \\
\bottomrule

\end{tabular}}
\label{tab:supervision_ablation}
\vspace{-1.5em}
\end{table}

\begin{figure}[h]
\centering
\vspace{-1em}
\hspace{-1em}
\includegraphics[width=0.49\textwidth]{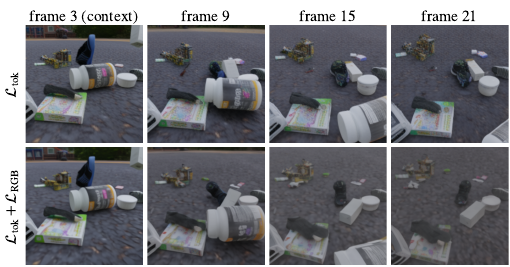}
\vspace{-2.em}
\caption{\textbf{RGB supervision makes rollouts lose color.}
RGB rollouts from DINOv3 finetuned with $\mathcal{L}_\text{tok}$ and with $\mathcal{L}_\text{tok}+\mathcal{L}_\text{RGB}$. See the full results and the curve plot in Fig.~\ref{fig:supp_rgb_gray}.}
\vspace{-1.4em}
\label{fig:rgb_gray_vis}
\end{figure}

\nl{\emph{Physics, not pixels, makes a better latent.}}
Finetuning with physical supervision improves every encoder's rollouts in tracking and rigidity.
RGB supervision does not substitute for it (\cref{tab:supervision_ablation}): with the RGB loss alone, DINOv3's tracking stays near the frozen encoder, while rigidity and appearance become worse than frozen.
Adding the RGB loss to the physical losses improves RGB reconstruction (FID 37.5 \vs 43.1) but not integrity, and rollouts degrade faster in appearance (FID 74.4 \vs 69.2). Qualitatively, their frames gradually turn gray (Fig.~\ref{fig:rgb_gray_vis}).

\subsection{Robotics Application}
\label{sec:exp_pointworld}
A main goal of physical world models is to enable physical agents.
We therefore ask whether the choices identified on Kubric, a DINOv3 state with 4D finetuning, help build an accurate and useful world model on real robot data.
We evaluate it on 3D point flow prediction and on rope manipulation with model-predictive control.

\subsubsection{3D Point Flow Prediction}
\para{Task.}
Following PointWorld~\cite{PointWorld}, the model observes a single frame and the gripper's future motion and predicts the 3D trajectories of scene points over the next 10 frames.
PointWorld takes point clouds lifted from RGB-D inputs, and represents the gripper motion as 3D point flows, whereas our model takes only the first RGB frame and the gripper trajectory rendered into 2D hint maps (\cref{sec:method_wm}).
In both, each point starts at its ground-truth position in the first frame and moves by the predicted 3D displacement.

\para{Data and metrics.}
We use the PointWorld release of DROID~\cite{khazatsky2024droid}, which provides 3D point flows for real manipulation videos, with the provided train/test split.
PointWorld evaluates moving scene points selected by confidence thresholding, but depth jitter still lets many noisy static points through, so PointWorld-L improves over predicting no motion by only 21\% (3.14 \vs 3.98\,cm).
We therefore follow MoRE~\cite{zhu2026more} and evaluate points on the manipulated object: a vision-language model~\cite{bai2025qwen3} names the object, SAM~3~\cite{carion2026sam} segments it, and we drop the clip if it lies more than 25\,cm from the gripper.
To further remove noise, we drop points whose depth jumps by more than 10\,cm between consecutive frames.
For training, we additionally use three sets (paperbag, rope, and sloth) from PGND~\cite{zhang2024particle} to support the MPC manipulation.  
We report the mean 3D error (cm) of the object's points over the 10 predicted frames, averaged per clip, and separate points that move more than 2\,cm (Moving) and the rest (Static).
All models are evaluated with the same camera, points, and visibility masks.


\para{Results.}
\cref{tab:pointworld} compares PhyState with PointWorld~\cite{PointWorld} and the video-latent baseline. \cref{tab:pointworld_latent} compares latents on the same data.

\begin{figure}[t]
\centering
\hspace{-1em}
\includegraphics[width=0.48\textwidth]{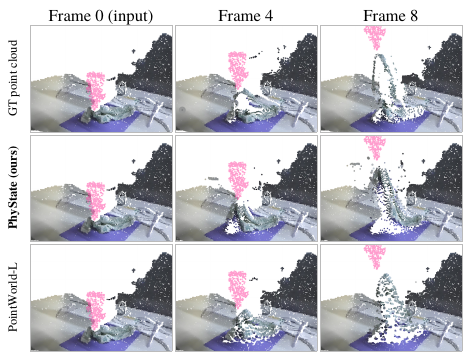}
\vspace{-0.5em}
\caption{\textbf{Qualitative comparisons with PointWorld-L.}
PhyState predicts a continuous deformation of the cloth. The grippers (pink points) are the input conditions. 
}
\label{fig:droid_qua_2}
\end{figure}

\begin{figure}[t]
\centering
\hspace{-1em}
\includegraphics[width=0.49\textwidth]{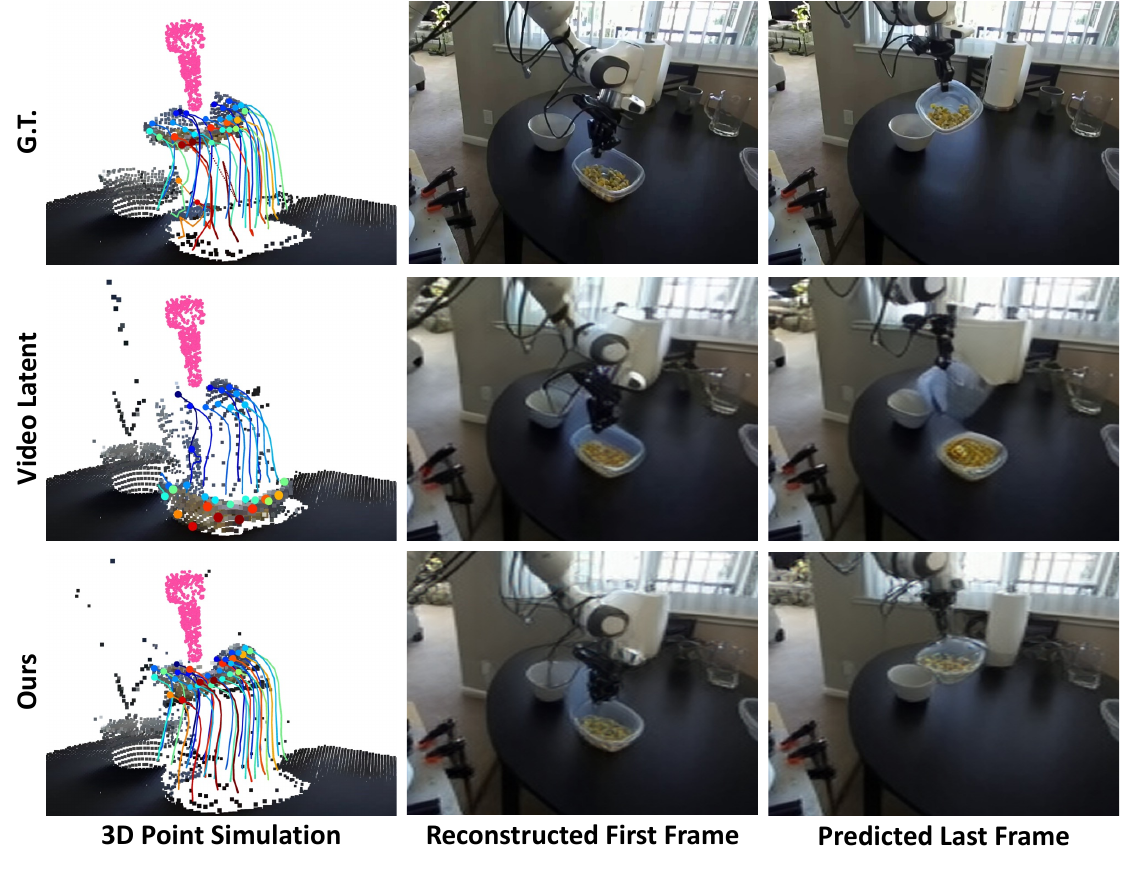}
\vspace{-2.em}
\caption{\textbf{Qualitative comparison on DROID.}
The robot lifts a container from the table (gripper points in pink).
The video baseline leaves the container on the table and generates a new one in the gripper, failing to keep the object's identity, so the tracks read from its frames are wrong.
The DINOv3 model moves the container with the gripper correctly.}
\vspace{-.6em}
\label{fig:droid_qual}
\end{figure}

\nl{\emph{Our world model is competitive with a point-based 3D model.}}
Our DINOv3 world model matches PointWorld-L overall (1.30\,cm) and outperforms PointWorld-S on every split, given a single RGB image and gripper conditions as model inputs.
It is more accurate on static points, while PointWorld-L remains more accurate on moving points. It also outperforms the video-latent baseline on every split.
Fig.~\ref{fig:droid_qua_2} shows a comparison with PointWorld-L and Fig.~\ref{fig:droid_qual} shows a failure case of the video baseline, where it fails to keep the object's identity and predicts wrong tracks.
See more qualitative comparisons in Fig.~\ref{fig:supp_droid_qual_1}.

\begin{table}[b]
\vspace{-1em}
\centering
\caption{\textbf{Comparison with existing world models on PointWorld-DROID}. Error (cm) of the manipulated object's points over 10 predicted frames; Moving / Static: points that move more / less than 2\,cm.  Params: PointWorld's include its frozen DINOv3-L encoder; for the others, world model + tokenizer. The standard deviation of PhyState over 3 seeds is 0.006\,cm.}
\small
\newcommand{\gc}[1]{\textcolor{gray}{#1}}
\resizebox{\columnwidth}{!}{%
\begin{tabular}{lccccc}
\toprule
Method & Input & Params & All$\downarrow$ & Static$\downarrow$ & Moving$\downarrow$ \\
\midrule
\gc{No motion}                 & \gc{--} & \gc{--}   & \gc{3.11} & \gc{0.50} & \gc{4.17} \\
\midrule
PointWorld-S~\cite{PointWorld} & RGB-D & 353M        & 1.63 & 1.46 & 1.99 \\
PointWorld-L~\cite{PointWorld} & RGB-D & 1.29B       & \textbf{1.30} & 1.21 & \textbf{1.71} \\
Video-latent baseline          & RGB   & 465M + 705M & 1.65 & 0.94 & 2.31 \\
PhyState (Ours)                & RGB   & 465M + 709M & \textbf{1.30} & \textbf{0.88} & 1.91 \\
\bottomrule
\end{tabular}}
\label{tab:pointworld}
\end{table}

\nl{\emph{The choice of state matters on robot data.}}
As on Kubric, how well a tokenizer decodes real frames does not determine how accurate its world model is.
The finetuned DINOv3, V-JEPA~2.1 causal, and OpenD4RT tokenizers decode real frames equally well, but DINOv3 yields the best world model.
4D finetuning still helps DINOv3 itself.
See failure cases (Fig.~\ref{fig:supp_droid_failure}) in the supplementary.

\begin{table}[t]
\vspace{-.8em}
\centering
\caption{\textbf{Latent study on PointWorld-DROID}. Error (cm) as in \cref{tab:pointworld}. Left: each tokenizer decoding the real future frames, an upper bound for its world model. Right: the world model built on it, with the same data and dynamics architecture. 
}
\vspace{-.8em}
\small
\resizebox{\columnwidth}{!}{%
\begin{tabular}{l ccc ccc}
\toprule
& \multicolumn{3}{c}{Tokenizer on real frames $\downarrow$} & \multicolumn{3}{c}{World model $\downarrow$} \\
\cmidrule(lr){2-4}\cmidrule(lr){5-7}
Encoder & All & Static & Moving & All & Static & Moving \\
\midrule
Video-latent baseline          & 0.95 & 0.74 & 1.71 & 1.65 & 0.94 & 2.31 \\
OpenD4RT, ft        & \textbf{0.87} & \textbf{0.69} & \textbf{1.42} & 1.56 & 0.94 & 2.23 \\
V-JEPA 2.1 (C), ft  & 0.88 & 0.70 & 1.44 & 1.47 & 0.94 & 2.11 \\
DINOv3, frozen      & 0.99 & 0.70 & 1.56 & 1.44 & \textbf{0.86} & 2.09 \\
DINOv3, ft          & \textbf{0.87} & 0.70 & \textbf{1.42} & \textbf{1.30} & 0.88 & \textbf{1.91} \\
\bottomrule
\end{tabular}}
\label{tab:pointworld_latent}
\vspace{-1.2em}
\end{table}

\begin{figure}[t]
\centering
\hspace{-1em}
\includegraphics[width=0.49\textwidth]{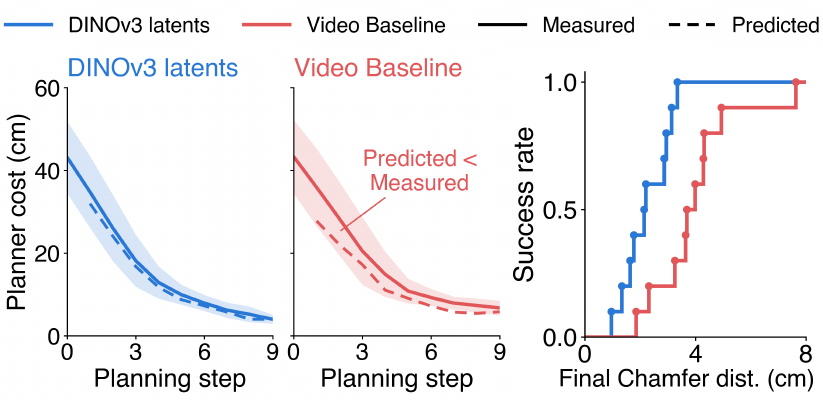}
\vspace{-1.8em}
\caption{\textbf{Rope manipulation with MPC.} Left: planner cost for the two models, measured after execution (solid: mean over 10 trials; shaded: $\pm 1$ std) and predicted by the world model (dashed). Right: success rate over 10 trials with varying distance thresholds.}
\vspace{-1.em}
\label{fig:robot_mpc_exp}
\end{figure}


\subsubsection{Rope Manipulation with Model-Predictive Control}
\para{Setup.}
We use the world models for model-predictive control in a real-world rope manipulation task.
Given a goal rope configuration, at each of 9 planning steps the planner samples $48$ candidate gripper trajectories, predicts the resulting rope points with the world model, executes the candidate with the lowest predicted Chamfer distance to the goal, and replans from the new observation.
We run 10 trials per model and report the success rate as a function of the final Chamfer distance to the goal.

\para{Results.}
Fig.~\ref{fig:robot_mpc_exp} shows the success rate and predicted and measured cost. 
With DINOv3 latents, the predicted cost closely tracks the cost measured after execution, while the video baseline's predictions are overoptimistic, so its planner makes little progress.
As a result, the DINOv3 world model reaches a higher success rate at every threshold.
See Fig.~\ref{fig:supp_rope_mpc} for full trajectory visualizations.

\section{Conclusions}
We presented PhyState, a world model that forecasts 3D point tracks, velocities, and collisions from RGB by generating in the latent space of a pretrained encoder. Comparing five encoders, we found that good perception does not imply good forecasting, and that 4D supervision, not RGB reconstruction, makes a better latent. With 4D-finetuned DINOv3, PhyState matches PointWorld-L on 3D point prediction from a single RGB frame and outperforms a video-latent world model in MPC rope manipulation. 

\vspace{+.5em}
\nl{Limitations.}
The consistency analysis uses synthetic rigid-object scenes, and motion metrics stop at the first collision.
The velocity and collision predictions are not enabled in robotics due to data scarcity. 

\clearpage
{
    \small
    \bibliographystyle{ieeenat_fullname}
    \bibliography{main}
}


\clearpage
\onecolumn
\setcounter{page}{1}
\begin{center}
  \Large
  \textbf{\thetitle}\\[0.5em]
  Supplementary Material\\[1.0em]
\end{center}

This supplementary material gives implementation details (\cref{sec:imp_detail}), additional qualitative and robot results (\cref{sec:supp_qual}), and the metric definitions and full results on Kubric (\cref{sec:supp_kubric}).
We recommend viewing the website, where we include the 4D viewer for the real-world demo and the Kubric scenes, comparisons of DROID predictions, and the rope manipulation comparisons. 

\section{Implementation Details}
\label{sec:imp_detail}

\subsection{Architecture Details}

\para{Bottleneck.}
In \cref{eq:bottleneck}, $W_\downarrow\in\mathbb{R}^{d\times C}$ and $W_\uparrow\in\mathbb{R}^{C\times d}$ ($d=32$) are per-token linear maps preserving spatial and temporal resolution. We initialize $W_\downarrow$ with the top-32 PCA directions of the encoder features, $W_\uparrow=W_\downarrow^\top$, and $\mu$ with the feature mean. Both maps remain fixed in the frozen regime and are updated end-to-end in the finetuned regime.

\para{4D decoder.}
Following D4RT~\cite{zhang2026d4rt}, the 405M-parameter decoder comprises two modules:
\begin{itemize}[leftmargin=*,nosep]
    \item \textit{Self-attention module:} Projects $\hat F_{1:T}$ to width 1408 and applies 10 bidirectional transformer blocks alternating frame-level and global self-attention for scene tokens, initialized from the last 10 blocks of the 40-block OpenD4RT encoder.
    \item \textit{Cross-attention module:} Uses 8 blocks (width 1280) where independent queries cross-attend to the scene tokens. Each query embedding sums a linear projection of sinusoidal encodings, learned embeddings for $(t_\text{src}, t_\text{tgt}, t_\text{cam})$, and bilinearly sampled local latent features $\hat F_{t_\text{src}}(u,v)$ (replacing D4RT's raw RGB patches). Linear heads predict 3D/2D position, visibility, displacement, normal, confidence, velocity, and collision. All weights except the new velocity and collision heads are initialized from OpenD4RT.
\end{itemize}

\para{Dynamics model.}
Adapted from MIRA~\cite{MIRA}, the 314M-parameter base model has 13 blocks (width 1152, 16 heads) operating on the $16\times16$ latent grid. Each block applies spatial self-attention, causal temporal self-attention per spatial location, and a SwiGLU MLP, using factorized 3D RoPE. Relative camera pose (translation + 6D rotation) and noise level $\tau_t$ embeddings are summed to modulate each block via AdaLN, and the linearly projected previous clean latent $z_{t-1}$ is added to frame $t$'s input tokens.

\para{Adaptation to robot manipulation.}
The 465M-parameter robot model switches temporal attention to bidirectional and adds a trainable ControlNet~\cite{zhang2023controlnet} copy of the first 6 base blocks via zero-initialized linear layers. Rasterized from 500 gripper points at $512\times512$, the 12-channel hint map encodes occupancy (1), depth (1), forward/backward image-space and depth motion (6), gripper opening (1), and camera-frame surface normals (3). A lightweight convolutional encoder downsamples this hint to 32 channels at $16\times16$ and adds it to the ControlNet input. For multi-view clips, view latents are tiled spatially so spatial attention spans all views, with relative camera poses injected via AdaLN.

\para{RGB decoder.}
The RGB decoder is the ViT-XL decoder of RAE~\cite{zheng2025rae,singh2026raev2} with 28 layers (416M parameters), initialized from the released decoder for DINOv3-L. For encoders with a different feature dimension, we re-initialize its input projection. On Kubric we use this decoder for every encoder, including the Wan2.2 VAE.

\subsection{Encoder Details}

All encoders (\cref{tab:supp_encoders}) map $256\times256$ inputs to a $16\times16$ grid per frame. 

\para{Features.}
For DINOv3~\cite{simeoni2025dinov3}, V-JEPA~2.1~\cite{murlabadia2026vjepa2_1}, and VGGT-$\Omega$~\cite{wang2026vggtomega}, following RAEv2~\cite{singh2026raev2} and MIRA~\cite{MIRA}, we take the features of blocks $12,14,\dots,24$, average them, and add the last block again.
OpenD4RT~\cite{OpenD4RT} uses its first 30 encoder blocks (blocks 31--40 initialize the 4D decoder for all encoders). Wan2.2 VAE~\cite{wan2025wan} uses its channel-normalized posterior mean.

\para{Causality.}
DINOv3 and V-JEPA~2.1 (F) run per frame. V-JEPA~2.1 (C), VGGT-$\Omega$'s inter-frame blocks, and OpenD4RT's global blocks use block-causal masks; Wan2.2 VAE is causal by design. Temporally compressed encoders receive repeated input frames ($2\times$ for V-JEPA~2.1 and OpenD4RT; $4\times$ after frame 1 for Wan2.2 VAE) to maintain one latent per input frame.

\begin{table*}[h]
\centering
\caption{\textbf{Encoders and tokenizers.} $C$: feature dimension before the bottleneck. Frames: how often each input frame is repeated so that one latent corresponds to one frame. Var.: variance of the encoder features explained by the 32 principal components that initialize the bottleneck. Tokenizer params: encoder, bottleneck, and 4D query decoder (405M without the encoder).}
\footnotesize
\setlength{\tabcolsep}{5pt}
\resizebox{\ifdim\width>\linewidth\linewidth\else\width\fi}{!}{%
\begin{tabular}{l l c c l l c c c}
\toprule
Encoder & Backbone & Encoder params & $C$ & Feature & Temporal context & Frames & Var. & Tokenizer params \\
\midrule
DINOv3~\cite{simeoni2025dinov3}            & ViT-L/16                       & 303M & 1024 & 7 layers          & per frame    & $\times1$ & 0.84 & 709M \\
V-JEPA 2.1 (F)~\cite{murlabadia2026vjepa2_1} & ViT-L/16         & 305M & 1024 & 7 layers          & per frame    & $\times2$ & 0.62 & 710M \\
V-JEPA 2.1 (C)~\cite{murlabadia2026vjepa2_1} & ViT-L/16          & 305M & 1024 & 7 layers          & block-causal & $\times2$ & 0.60 & 710M \\
VGGT-$\Omega$~\cite{wang2026vggtomega}     & 1B aggregator                  & 908M & 2048 & 7 layers          & block-causal & $\times1$ & 0.91 & 1.32B \\
OpenD4RT~\cite{OpenD4RT}                   & ViT-g, first 30 of 40 blocks & 762M & 1408 & block 30 & block-causal & $\times2$ & 0.76 & 1.17B \\
Wan2.2 VAE~\cite{wan2025wan}               & TI2V-5B VAE encoder            & 150M & 48   & posterior mean    & causal       & $\times4$ & 0.96 & 552M \\
\bottomrule
\end{tabular}}
\label{tab:supp_encoders}
\end{table*}

\subsection{Kubric Data Details}


\para{Data generation.}
We generate the scenes with the MOVi worker of Kubric~\cite{Kubric}: 29.5k for training and 1,500 for validation, rendered at $256\times256$ without motion blur.
A scene has 10--20 static and 1--3 thrown objects from Google Scanned Objects, and the camera moves on a straight line while looking at the scene center.
We track 4,096 points per scene, 25\% on the floor and the rest on object surfaces.

\para{Velocity and collision labels.}
Velocities are expressed in $t_\text{cam}$ coordinates, scaled identically to 3D points, and zeroed for static points. 
Collisions are derived from the 240\,Hz simulator contact forces: a collision is a contact onset between two bodies or, for bodies already in contact, a jump of their normal force $f$ with $f_t>3f_{t-1}+0.05$\,N (to separate a new impact from sliding), provided the closing speed at the contact point exceeds $0.5$\,m/s.
Each collision labels all points of the objects involved, but not the floor.

\subsection{Training and Inference Details}

\begin{table*}[b]
\centering
\caption{\textbf{Training hyperparameters.} Tokenizer learning rates are listed for new modules / the pretrained 4D decoder / the pretrained encoder (finetuned regime only). Trainable parameters of the tokenizer are for finetuned DINOv3. Runs use 16 H200 GPUs.}
\footnotesize
\setlength{\tabcolsep}{5pt}
\resizebox{\ifdim\width>\linewidth\linewidth\else\width\fi}{!}{%
\begin{tabular}{l cc cc}
\toprule
& \multicolumn{2}{c}{Kubric} & \multicolumn{2}{c}{Robot data (DROID, PGND)} \\
\cmidrule(lr){2-3}\cmidrule(lr){4-5}
& Tokenizer & Dynamics model & Tokenizer & Dynamics model \\
\midrule
Initialization     & pretrained encoder, OpenD4RT & random & Kubric tokenizer & Kubric dynamics model \\
Trainable params   & 405M (frozen) / 709M (finetuned) & 314M & 709M & 465M \\
Learning rate      & $3{\times}10^{-4}$ / $2{\times}10^{-4}$ / $1{\times}10^{-4}$ & $2{\times}10^{-4}\to2{\times}10^{-5}$ & $6{\times}10^{-5}$ / $4{\times}10^{-5}$ / $2{\times}10^{-5}$ & $2{\times}10^{-4}\to2{\times}10^{-5}$ \\
Schedule           & 500 warmup steps, cosine & 1 warmup epoch, linear & 200 warmup steps, cosine & 500 warmup steps, linear \\
Training length    & 60k steps & 19 epochs (39.4k steps) & 157k steps & 8 epochs (37.2k steps) \\
Batch size         & 128 clips & 256 windows & 64 clips & 256 camera views \\
Frames per sample  & 24 & 7 & 11 & 11 \\
Queries per clip   & 1{,}024 & -- & 1{,}024 & -- \\
\bottomrule
\end{tabular}}
\label{tab:supp_hparams}
\end{table*}

Hyperparameters are listed in \cref{tab:supp_hparams}.

\para{Tokenizer training.}
Following D4RT~\cite{zhang2026d4rt}, $\mathcal{L}_\text{4D}$ in \cref{eq:tok_loss} is
\begin{equation}
\mathcal{L}_\text{4D}=\mathcal{L}_\text{3D}+0.1\,\mathcal{L}_\text{2D}+0.1\,\mathcal{L}_\text{vis}+0.1\,\mathcal{L}_\text{disp}+0.4\,\mathcal{L}_\text{normal}+0.2\,\mathcal{L}_\text{conf},
\end{equation}
where $\mathcal{L}_\text{3D}$ is a confidence-weighted L1 loss on mean-depth-normalized points transformed via $\operatorname{sign}(x)\log(1+|x|)$. We set $\lambda_v=0.1$, $\lambda_c=0.05$ (positive-class weight 2), and $\lambda_\text{feat}=0.5$ (against a frozen encoder copy $F^\text{ref}_t$). Queries sample visible source/target frames uniformly with $t_\text{cam}=t_\text{tgt}$. Training takes 12\,h for frozen DINOv3 and 21\,h for finetuned DINOv3.

\para{Patch consistency loss.}
For training queries visible in target frame $t\neq s$, $\mathcal{L}_\text{cons}$ computes cross-entropy (temperature 0.07) over the cosine similarities between the bilinearly sampled latent at $(u,v)$ in frame $s$ and all 256 tokens of frame $t$, targeting the token containing the ground-truth location.

\para{RGB supervision \& decoder training.}
For $\mathcal{L}_\text{tok}+\mathcal{L}_\text{RGB}$, an RGB decoder is trained jointly using MIRA's L1 + adaptive LPIPS loss~\cite{MIRA,zhang2018lpips} (weight 0.5). For $\mathcal{L}_\text{RGB}+\mathcal{L}_\text{feat}$, the encoder and bottleneck are trained with these two losses first, then frozen while training the 4D query decoder with $\mathcal{L}_\text{4D}+\lambda_v\mathcal{L}_\text{vel}+\lambda_c\mathcal{L}_\text{col}$. Standalone RGB decoders (\cref{tab:main}) are trained on frozen $\hat F_t$ for 12k steps with equal-weight L1 + LPIPS.

\para{Dynamics model \& inference.}
Latents are standardized per channel and spatial position across the training set. We train on 7-frame windows with independent per-frame noise levels under diffusion forcing~\cite{chen2024diffusionforcing} using Muon~\cite{jordan2024muon} for weight matrices and AdamW elsewhere (5--13\,h). At inference, we sample 1 frame at a time (50 Euler steps) using a sliding context window that grows from $K=4$ to 6 frames, then un-standardize latents for the 4D decoder.

\para{Cosmos-Edge.}
We finetune the 4B-parameter Cosmos-Edge~\cite{nvidia2026cosmos3}, with its understanding tower frozen, on the 29.5k Kubric scenes upsampled to $512\times512$.
Training runs for 28k steps (11\,h on 16 H200 GPUs).
Given 4 clean context frames and the relative camera poses, it jointly generates the 20 future frames with 30 sampling steps and no guidance.
The outputs are downsampled to $256\times256$ and read out by the finetuned OpenD4RT tokenizer.

\subsection{Robotics Details}

\para{Data.}
The PointWorld release of DROID~\cite{PointWorld,khazatsky2024droid} provides 3D point flows for two external cameras, with RGB frames from the raw DROID videos.
A clip has 11 frames at 7.5\,Hz.
We use the released split, with 590k training clips (1.18M camera views) and 51k test clips, and add the paperbag, rope, and sloth sets of PGND~\cite{zhang2024particle} (4 cameras, 19k training camera views).

\para{Evaluation set.}
Following MoRE~\cite{zhu2026more}, a vision-language model~\cite{bai2025qwen3} names the manipulated object from the first and last frames, and SAM~3~\cite{carion2026sam} segments it in the first frame.
We keep clips whose mask has at least 150 pixels and whose object lies within 25\,cm of the gripper.
We then drop clips where the selected object is the cable and views where less than half of the gripper is inside the field of view, and mask points whose depth jumps by more than 10\,cm between consecutive frames.
This leaves 6,966 clips.
The same filter gives the 95k DROID training views for the tokenizer.
We score the points that PointWorld marks as visible and confident, average the error over the points and frames of a clip, and report the mean over clips. 

\para{Baselines.}
We run PointWorld-S/L~\cite{PointWorld} on our filtered evaluation set.
The video-latent baseline trains the same dynamics model with the same recipe on frozen Wan2.2 VAE latents.
Its frames are decoded with the Wan2.2 VAE decoder (555M parameters) that is finetuned on the same data, and our finetuned DINOv3 tokenizer reads the points from the decoded frames.

\para{Model-predictive control.}
The planner uses the world model and tokenizer of \cref{tab:pointworld} with a single camera.
At each planning step it evaluates 48 candidate actions: the gripper grasps the rope at one of 6 sampled points, lifts it by 1\,cm, and moves it along one of 8 straight-line directions in the table plane over the 10 predicted frames.
It executes the candidate with the lowest predicted Chamfer distance to the goal, up to the frame at which that distance is lowest.
The video-latent baseline uses the same planner.

\clearpage
\section{Additional Qualitative Results}
\label{sec:supp_qual}

\subsection{Real-World Demo Results}
\label{sec:supp_real_world_demo}
\begin{figure*}[h]
\centering
\includegraphics[width=0.75\textwidth]{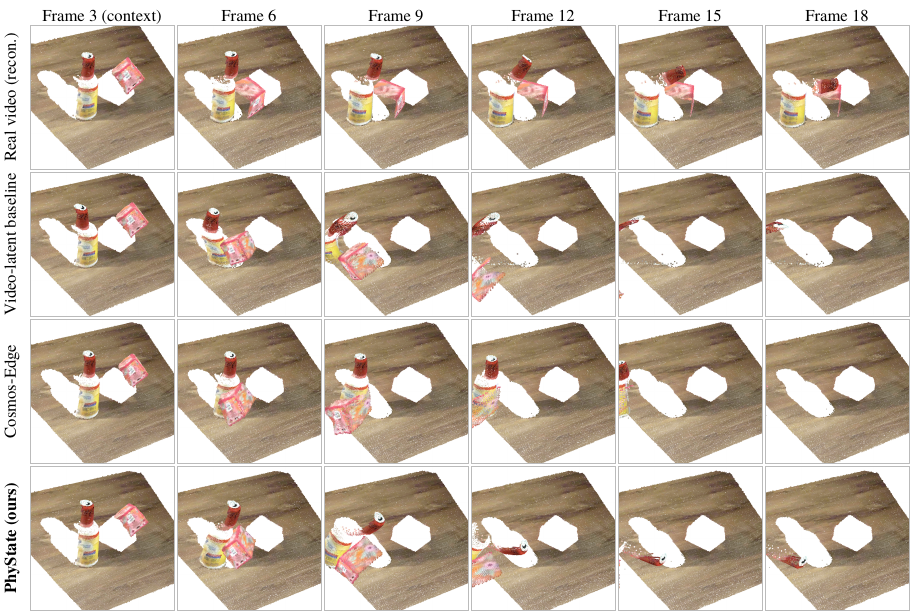} \\
\includegraphics[width=0.75\textwidth]{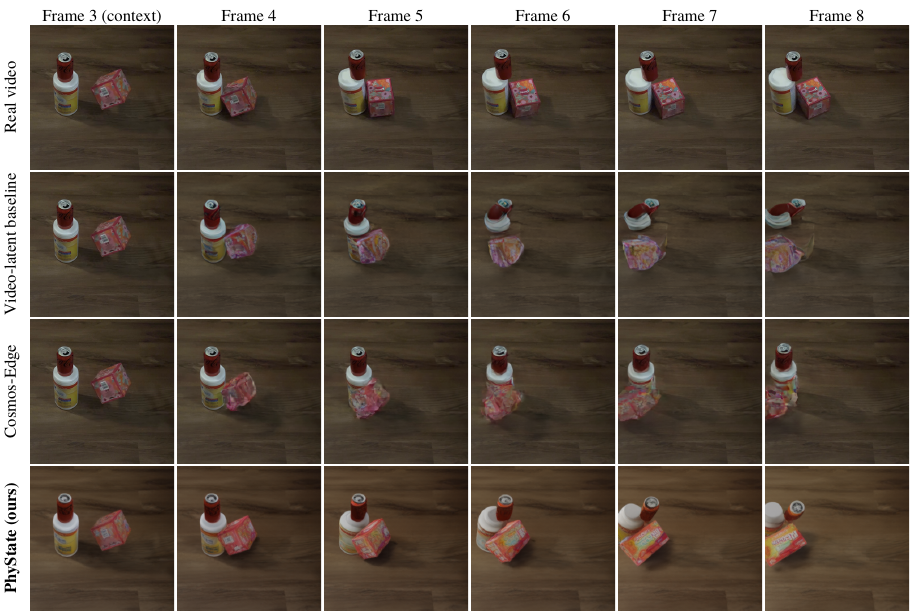}
\vspace{-.5em}
\caption{\textbf{Real-world demo comparison.}
We visualize the 4D point cloud (top, frames 3--18) and the RGB predictions around the collision (bottom, frames 3--8).
All frames are shown on the attached HTML page.}
\label{fig:supp_real_world_demo}
\end{figure*}

We compare PhyState with the video-latent baseline and the finetuned Cosmos-Edge model in Fig.~\ref{fig:supp_real_world_demo}. The video-latent baseline fails to preserve the rigidity of the can, and neither baseline keeps the box rigid. Both also fail to capture the actual dynamics, in which the bottle is pushed away and the can then falls, and neither produces reasonable RGB predictions. PhyState keeps the objects rigid and predicts the correct sequence of events. PhyState also predicts better RGB here, though the appearance still drifts over the rollout because the PhyState model used here is trained only on synthetic Kubric data.

\subsection{Additional Kubric Results}

\begin{figure*}[h]
\centering
\includegraphics[width=0.75\textwidth]{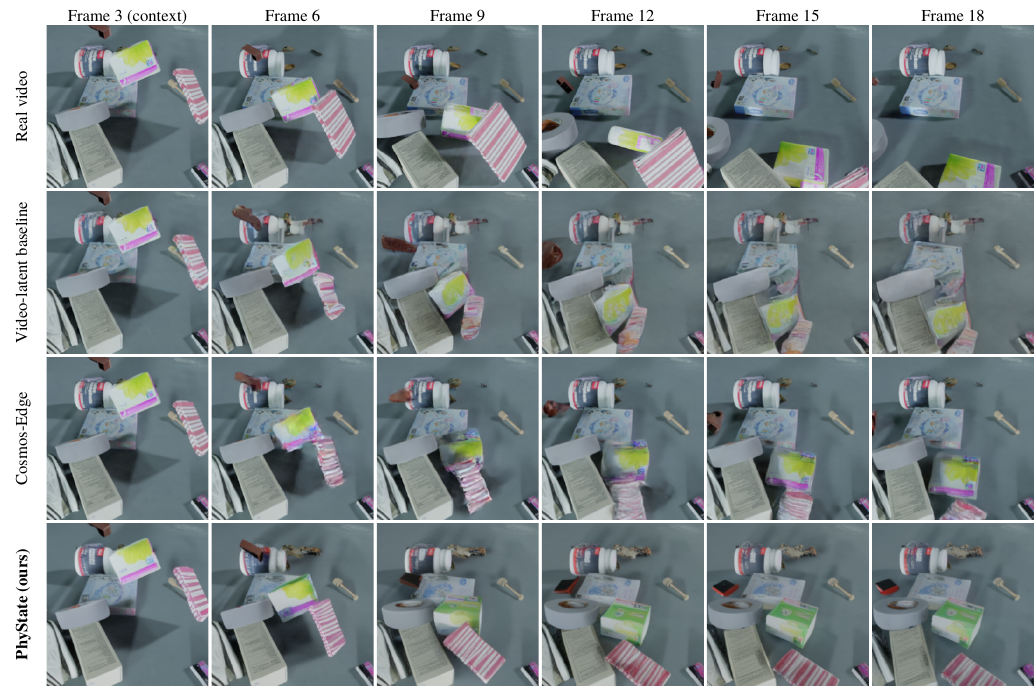} \\
\includegraphics[width=0.75\textwidth]{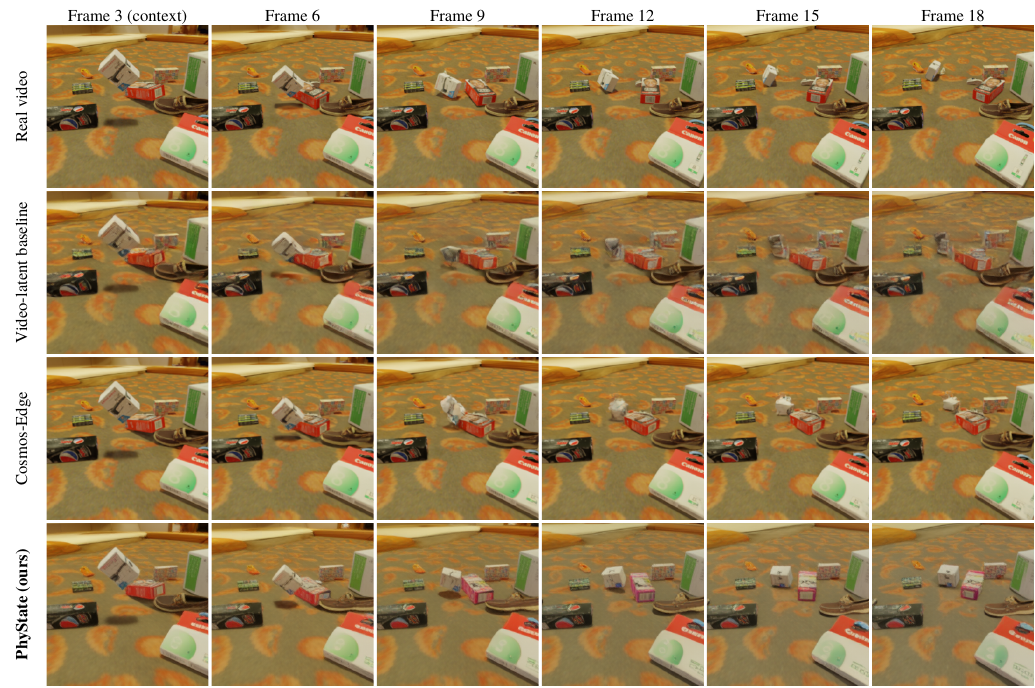}
\caption{\textbf{Additional qualitative comparison on Kubric.}
After the collision, the video-latent baseline and Cosmos-Edge lose the shape or texture of the moving objects, while PhyState preserves them.}
\label{fig:supp_kubric_qual}
\end{figure*}

Fig.~\ref{fig:supp_kubric_qual} compares RGB predictions on two scenes.
The failures of the two video models are visible directly in their frames, so they do not come from the tokenizer that reads out their physics.
After the collision, the video-latent baseline and Cosmos-Edge no longer preserve the integrity of the moving objects: their shapes and textures change, or fade into the background.
PhyState preserves the shape of the objects through the collision, although their texture diverges slightly from the ground truth.
Its frames are also less sharp than those of Cosmos-Edge, consistent with its higher FID in \cref{tab:kubric_compare}.

\clearpage

\subsection{Additional DROID Results}

\begin{figure}[h]
\centering
\includegraphics[width=1.\textwidth]{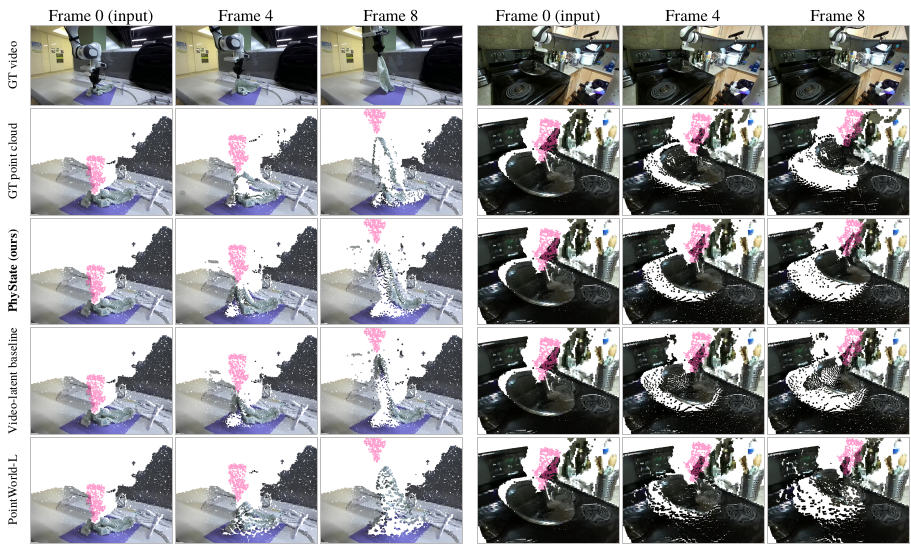}
\vspace{-0.5em}
\caption{\textbf{Qualitative results on DROID.}
The robot lifts a cloth and moves a glass lid.
PhyState predicts a continuous deformation of the cloth and preserves the shape of the lid. The grippers (pink points) are the input conditions. 
}
\label{fig:supp_droid_qual_1}
\end{figure}

\para{Qualitative results.}
\cref{fig:supp_droid_qual_1} shows two more examples.
In the first, the robot lifts a cloth.
PhyState predicts a $16\times16$ latent grid for every future frame and decodes any number of point tracks from it, since each query is answered independently, so its predicted deformation is continuous.
PointWorld-L passes all points through a point transformer and therefore operates on a voxel-downsampled point cloud (1.5\,cm), in which the points of a voxel share one displacement, and its prediction is less continuous.
In the second, the robot moves a glass lid, and PhyState preserves the shape of the lid, with complete tracks over its whole surface. 
More examples, with RGB, depth, and 3D point tracks, are on the HTML page.

\begin{figure}[h]
\centering
\includegraphics[width=1.\textwidth]{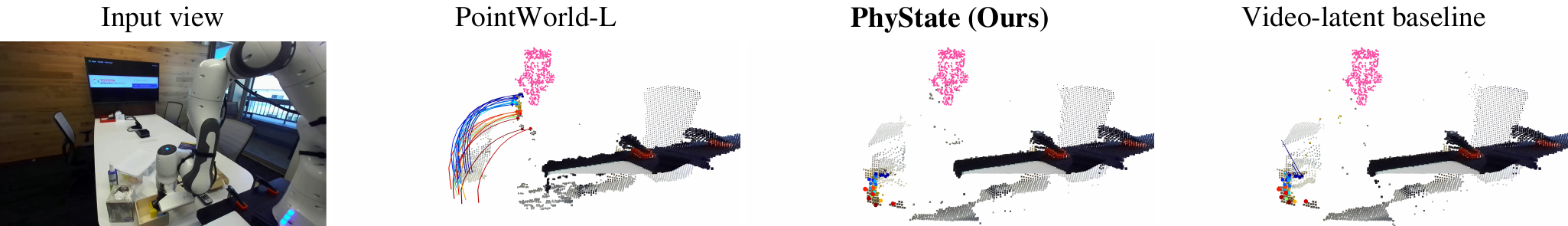}
\vspace{-1em}
\caption{\textbf{A failure case.} PhyState and the video-latent baseline fail to predict the movement of the objects together with the gripper, because the gripper is occluded in the input image. 
}
\label{fig:supp_droid_failure}
\end{figure}

\para{Failure case.}
When the gripper is occluded in the input image, PhyState can misjudge the gripper state and fail to move the object with the gripper (\cref{fig:supp_droid_failure}).

\clearpage
\subsection{Additional Rope Manipulation Visualization}

\begin{figure}[h]
\centering
\includegraphics[width=0.4\textwidth]{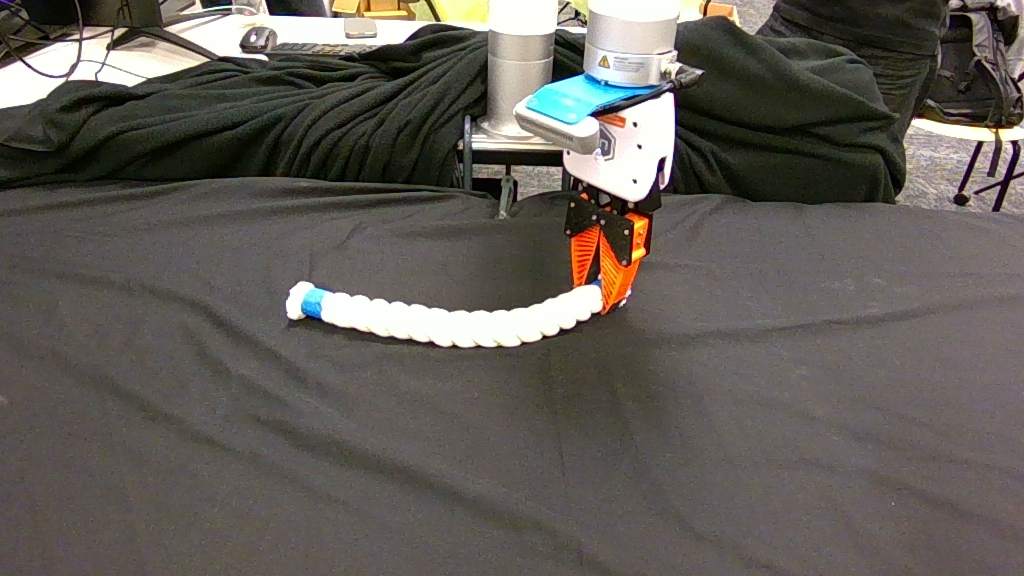}
\vspace{-0.5em}
\caption{\textbf{Rope manipulation setup}, shown from a third-person view.}
\label{fig:supp_mpc_setup}
\end{figure}

\begin{figure}[h]
\centering
\includegraphics[width=0.9\textwidth]{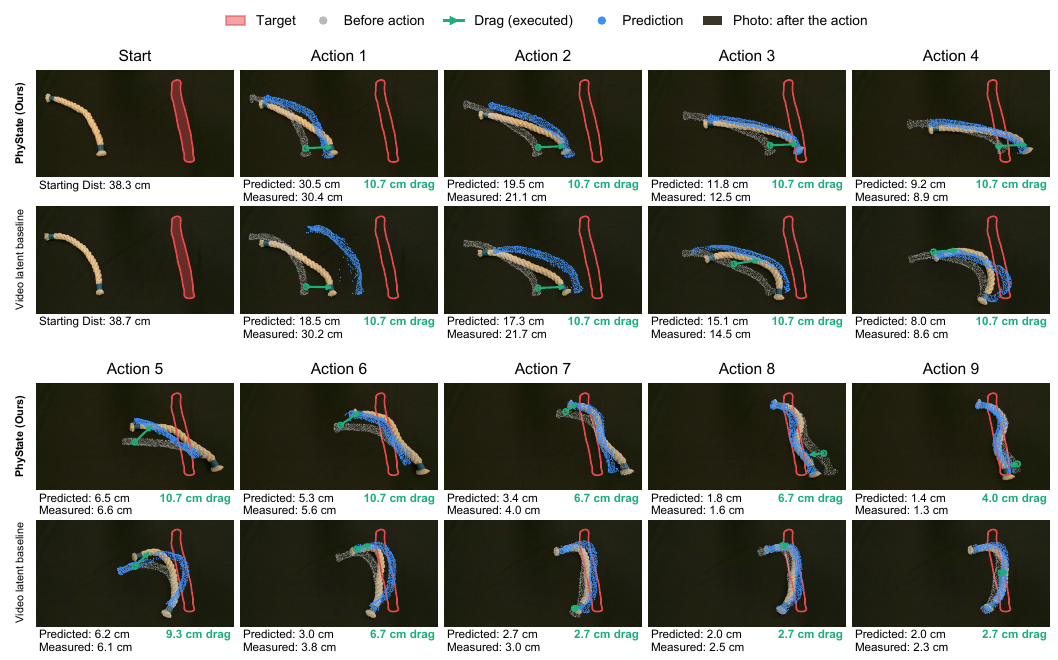}
\vspace{-0.5em}
\caption{\textbf{Rope manipulation comparison.}
One trial with the predictions and selected actions of PhyState and the video-latent baseline.
PhyState predicts the action outcome more accurately overall and ends closer to the goal.}
\label{fig:supp_rope_mpc}
\end{figure}

We visualize the experimental setup in \cref{fig:supp_mpc_setup} and the rope manipulation comparison between PhyState and the video-latent baseline in Fig.~\ref{fig:supp_rope_mpc}.

\clearpage
\section{Full Kubric Results}
\label{sec:supp_kubric}

\subsection{Metric Definitions}
\label{sec:supp_kubric_metrics}

\para{Setup.}
All queries start in the last context frame ($t_\text{src}=3$), with up to 48 points per object that are visible in frame 3.
Predictions are moved to world coordinates with the given camera poses and one scale per scene, fitted by least squares on the context frames.
We evaluate objects that move faster than 0.25\,m/s and are not in contact with anything in frame 3.

\para{Track (APD).}
Over the frames from 4 to the object's first collision, we compute the fraction of points whose 3D error is below 5, 10, 20, 40, and 80\,cm, and average the five fractions (APD~\cite{koppula2024tapvid3d}).

\para{Velocity (Dir., $|\mathbf{a}-\mathbf{g}|$).}
Both metrics use the output of the velocity head and are evaluated up to the first collision.
Dir.\ is the angle between the predicted and the ground-truth velocity.
$|\mathbf{a}-\mathbf{g}|$ is the deviation from gravity of the object's acceleration, computed by central differences of its predicted velocity over free-flight frames.

\para{Collision ($\pm1$).}
The collision probability of an object is the mean over its queried points, and its predicted first collision is the first frame from 4 on where this probability reaches 0.5.
We report the percentage of objects whose predicted first collision is within one frame of the ground truth.

\para{Rigid (Rig.$_{23}$).}
Rigidity is measured against the model's own prediction.
For each object, we take its predicted points in frame 3 as the reference shape and fit a rigid transform to its predicted points in frame 23 by robust least squares.
The object is rigid if at least 90\% of its points lie within 10\% of the object size of the transformed reference shape.
We report the percentage of rigid objects.

\para{Merge (Mrg.).}
For every colliding object pair, we check whether the two objects merge in the prediction.
We build the convex hull of each object's predicted points in frame 3 and move it with the object's fitted pose in later frames.
A pair is merged if, after the contact, the two hulls penetrate each other by at least 30\% of the extent of the smaller hull for at least 6 consecutive frames or until the end of the video.
We report the percentage of merged pairs.

\para{Read-out through RGB.}
The RGB read-out, the video-latent baseline, and Cosmos-Edge produce RGB frames.
The finetuned OpenD4RT tokenizer encodes the context and predicted frames and answers the same queries, and all metrics are computed as above.

\subsection{Patch Consistency}
\label{sec:supp_patch}

\begin{figure}[h]
\centering
\includegraphics[width=0.78\textwidth]{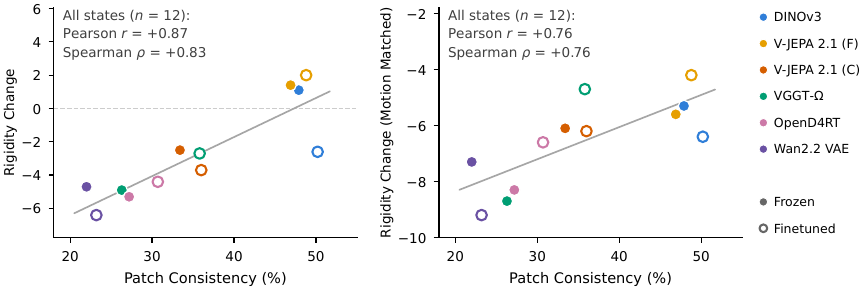}
\vspace{-0.5em}
\caption{\textbf{Patch consistency and rigidity change for all 12 states.}
Rigidity change is the rigidity of the rollout minus that of the tokenizer on the real video.
Left: as measured. Right: at matched motion.
Filled markers are frozen encoders and open markers are finetuned encoders.
The relation is significant in both cases.}
\label{fig:supp_patch_acc}
\end{figure}

\para{Relation to rigidity.}
\cref{fig:supp_patch_acc} (left) extends \cref{fig:patch_acc_corr} from the six frozen states to all 12 states of \cref{tab:main}.
The relation remains significant: patch consistency is correlated with the change in rigidity from the real video to the rollout, with Pearson $r=0.87$ and Spearman $\rho=0.83$ (both $p<0.001$).

\para{Matched motion.}
We verify that the relation above is not explained by how much objects move in the rollouts by repeating the comparison at matched motion.
We measure the displacement of every object between frame 3 and frame 23 relative to its size, split the objects into five bins at the quintiles of the displacement in the rollouts of the six frozen encoders, and average the rigidity of the five bins with equal weights.
This compares every tokenizer and world model under the same distribution of motion.
The relation remains significant (\cref{fig:supp_patch_acc}, right; $r=0.76$, $\rho=0.76$, both $p<0.01$).
The gain from $\mathcal{L}_\text{cons}$ also remains: at matched motion, the rollout rigidity is higher by 1.9 and 2.9 points for $\lambda=0.005$ and $\lambda=0.01$.

\vspace{-1.8em}
\subsection{Rollouts with RGB Supervision}
\begin{figure*}[h]
\centering
\vspace{-.5em}
\includegraphics[width=\textwidth]{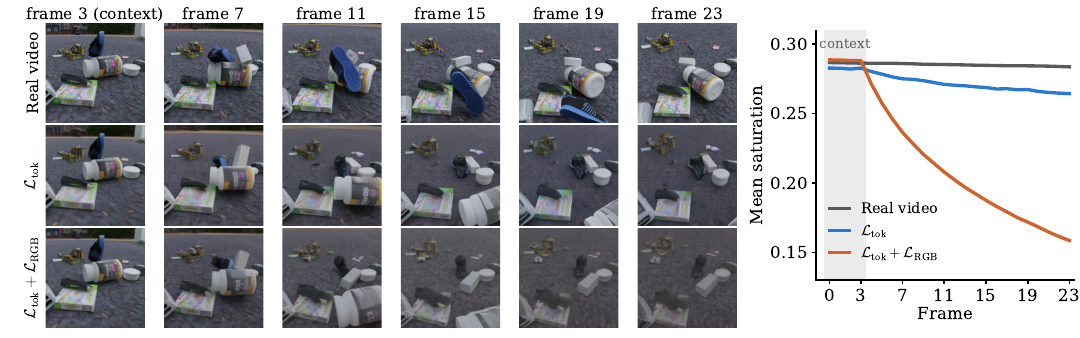}
\vspace{-1.5em}
\caption{\textbf{RGB supervision makes rollouts lose color.}
Left: decoded frames of a world-model rollout for DINOv3 finetuned with $\mathcal{L}_\text{tok}$ and with $\mathcal{L}_\text{tok}+\mathcal{L}_\text{RGB}$.
Right: mean color saturation of the frames over 500 validation scenes.
With the RGB loss, the saturation of the rollout drops to 56\% of that of the real video at the last frame, \vs 93\% without it.}
\label{fig:supp_rgb_gray}
\end{figure*}

\cref{fig:supp_rgb_gray} illustrates the appearance degradation reported in \cref{tab:supervision_ablation} for the tokenizer trained with $\mathcal{L}_\text{tok}+\mathcal{L}_\text{RGB}$.
Its frames lose color over the rollout.
We measure this with the mean HSV saturation of the decoded frames.
Reconstructions of the real video keep the saturation of the input for both tokenizers (0.28 at the last frame).
In rollouts, the saturation at the last frame falls to 0.16 with the RGB loss, compared with 0.26 without it and 0.28 for the real video, and it is lower than without the RGB loss in 99\% of the scenes.
The loss of color is thus caused by rolling out this latent, not by its decoder.

\vspace{-1.em}
\subsection{Full Results of Supervision Ablation}

\cref{tab:supp_ablation_full} reports all metrics for the tokenizers of \cref{tab:supervision_ablation}.
With the RGB loss alone, the tokenizer stays at the level of the frozen encoder on all physical metrics on the real video (\eg, APD 57.4 \vs 57.3), and its rollouts lose rigidity.
Adding the RGB loss to $\mathcal{L}_\text{tok}$ leaves the velocity and collision metrics of the rollout close to those of $\mathcal{L}_\text{tok}$.
The patch consistency loss with $\lambda=0.005$ matches or improves every physical metric of the tokenizer and of the rollout, with the largest gains in acceleration and rigidity of the rollout; only its reconstruction FID is slightly higher (44.2 \vs 43.1).
With $\lambda=0.01$, rollout rigidity is the highest, while tracking is slightly lower than with $\mathcal{L}_\text{tok}$ (46.6 \vs 47.2).

\begin{table*}[h]
\centering
\vspace{-.2em}
\caption{\textbf{Full results of the supervision comparison for DINOv3 on Kubric} (all metrics of \cref{tab:main} for the rows of \cref{tab:supervision_ablation}). Left: tokenizer on the real video; right: world-model rollout. \textbf{Bold}: best in each column. $\pm$: sample standard deviation over 3 generation seeds.}
\footnotesize
\setlength{\tabcolsep}{3pt}
\vspace{-.5em}
\resizebox{\ifdim\width>\linewidth\linewidth\else\width\fi}{!}{%
\begin{tabular}{l ccccccc ccccccc}
\toprule
& \multicolumn{7}{c}{Tokenizer on the real video} & \multicolumn{7}{c}{World-model rollout} \\
\cmidrule(lr){2-8}\cmidrule(lr){9-15}
& Tracking & \multicolumn{2}{c}{Velocity} & Collision & \multicolumn{2}{c}{Integrity} & RGB
& Tracking & \multicolumn{2}{c}{Velocity} & Collision & \multicolumn{2}{c}{Integrity} & RGB \\
\cmidrule(lr){2-2}\cmidrule(lr){3-4}\cmidrule(lr){5-5}\cmidrule(lr){6-7}\cmidrule(lr){8-8}
\cmidrule(lr){9-9}\cmidrule(lr){10-11}\cmidrule(lr){12-12}\cmidrule(lr){13-14}\cmidrule(lr){15-15}
Finetuning loss & APD$\uparrow$ & Dir.$\downarrow$ & $|\mathbf{a}{-}\mathbf{g}|\downarrow$ & ${\pm}1$\,\%$\uparrow$ & Rig.$_{23}\uparrow$ & Mrg.\,\%$\downarrow$ & FID$_{23}\downarrow$
        & APD$\uparrow$ & Dir.$\downarrow$ & $|\mathbf{a}{-}\mathbf{g}|\downarrow$ & ${\pm}1$\,\%$\uparrow$ & Rig.$_{23}\uparrow$ & Mrg.\,\%$\downarrow$ & FID$_{23}\downarrow$ \\
\midrule
None (frozen) & 57.3 & 6.7 & 1.44 & 92.3 & 52.0 & 0.93 & 44.8
    & 39.8$_{\pm 0.2}$ & 15.3$_{\pm 0.2}$ & 3.11$_{\pm 0.26}$ & 70.0$_{\pm 0.7}$ & 53.1$_{\pm 0.8}$ & 1.86$_{\pm 0.31}$ & 70.5$_{\pm 0.2}$ \\
$\mathcal{L}_\text{tok}$ & 66.0 & 5.3 & 1.18 & 92.4 & 61.0 & 0.79 & 43.1
    & 47.2$_{\pm 0.1}$ & 13.0$_{\pm 0.1}$ & 2.56$_{\pm 0.08}$ & 72.2$_{\pm 0.4}$ & 58.4$_{\pm 0.6}$ & \textbf{1.64}$_{\pm 0.13}$ & 69.2$_{\pm 0.1}$ \\
$\mathcal{L}_\text{tok}+\mathcal{L}_\text{RGB}$ & 66.0 & 5.3 & 1.24 & \textbf{94.6} & 59.7 & 0.77 & 37.5
    & 47.3$_{\pm 0.1}$ & \textbf{12.5}$_{\pm 0.1}$ & 2.45$_{\pm 0.05}$ & 72.0$_{\pm 1.1}$ & 56.9$_{\pm 0.5}$ & 1.81$_{\pm 0.09}$ & 74.4$_{\pm 0.1}$ \\
$\mathcal{L}_\text{RGB}+\mathcal{L}_\text{feat}$ & 57.4 & 6.7 & 1.43 & 93.7 & 51.2 & 0.98 & \textbf{35.2}
    & 40.6$_{\pm 0.1}$ & 14.6$_{\pm 0.2}$ & 2.99$_{\pm 0.06}$ & 71.4$_{\pm 0.3}$ & 48.8$_{\pm 0.2}$ & 2.17$_{\pm 0.25}$ & 81.0$_{\pm 0.2}$ \\
\midrule
$\mathcal{L}_\text{tok}+\mathcal{L}_\text{cons}$, $\lambda{=}0.005$ & \textbf{66.3} & \textbf{5.2} & \textbf{1.09} & 94.4 & \textbf{61.5} & \textbf{0.55} & 44.2
    & \textbf{48.0}$_{\pm 0.1}$ & 12.7$_{\pm 0.1}$ & \textbf{2.25}$_{\pm 0.08}$ & \textbf{72.3}$_{\pm 0.6}$ & 60.9$_{\pm 0.5}$ & \textbf{1.64}$_{\pm 0.03}$ & \textbf{69.0}$_{\pm 0.1}$ \\
$\mathcal{L}_\text{tok}+\mathcal{L}_\text{cons}$, $\lambda{=}0.01$ & 65.6 & 5.4 & 1.16 & 93.6 & 59.9 & 0.60 & 45.0
    & 46.6$_{\pm 0.1}$ & 13.1$_{\pm 0.1}$ & 2.69$_{\pm 0.18}$ & 72.0$_{\pm 0.3}$ & \textbf{62.0}$_{\pm 0.9}$ & 1.67$_{\pm 0.12}$ & 69.8$_{\pm 0.1}$ \\
\bottomrule
\end{tabular}}
\label{tab:supp_ablation_full}
\end{table*}

\vspace{-.8em}
\subsection{Seed Deviations of the Comparison with Video World Models}

\cref{tab:supp_compare_sd} repeats \cref{tab:kubric_compare} with the standard deviation over 3 generation seeds.
\vspace{-.5em}
\begin{table}[h]
\centering
\caption{\textbf{Seed deviations for \cref{tab:kubric_compare}.} World-model rollouts on Kubric; $\pm$: sample standard deviation over 3 generation seeds.}
\footnotesize
\setlength{\tabcolsep}{2pt}
\newcommand{\gc}[1]{\textcolor{black!40}{#1}}
\vspace{-.7em}
\resizebox{.6\linewidth}{!}{%
\begin{tabular}{l ccccccc}
\toprule
Method & APD$\uparrow$ & Dir.$\downarrow$ & $|\mathbf{a}{-}\mathbf{g}|\downarrow$ & ${\pm}1$\,\%$\uparrow$ & Rig.$_{23}\uparrow$ & Mrg.\,\%$\downarrow$ & FID$_{23}\downarrow$ \\
\midrule
Video-latent & 43.5$_{\pm 0.1}$ & 13.9$_{\pm 0.3}$ & 3.04$_{\pm 0.13}$ & 70.4$_{\pm 0.4}$ & 45.3$_{\pm 0.2}$ & 2.96$_{\pm 0.13}$ & 90.4$_{\pm 0.4}$ \\
PhyState (Ours) & 47.2$_{\pm 0.1}$ & 13.0$_{\pm 0.1}$ & 2.56$_{\pm 0.08}$ & 72.2$_{\pm 0.4}$ & 58.4$_{\pm 0.6}$ & 1.64$_{\pm 0.13}$ & 69.2$_{\pm 0.1}$ \\
\midrule
\gc{Cosmos-Edge$^{\dagger}$} & \gc{53.7$_{\pm 0.2}$} & \gc{9.1$_{\pm 0.1}$} & \gc{1.95$_{\pm 0.09}$} & \gc{81.0$_{\pm 0.2}$} & \gc{58.2$_{\pm 0.7}$} & \gc{2.19$_{\pm 0.09}$} & \gc{58.1$_{\pm 0.2}$} \\
\bottomrule
\end{tabular}}
\label{tab:supp_compare_sd}
\end{table}

\subsection{Direct \vs RGB Read-out}
\label{sec:supp_readout}
\cref{tab:readout} compares two read-outs of the same frozen rollout latents: decoding them directly with our 4D query decoder, and decoding them to RGB and reading the physics from the frames with the finetuned OpenD4RT tokenizer (Sec.~\ref{sec:supp_kubric_metrics}).
The better read-out reflects what each latent encodes.
Wan2.2 VAE latents preserve appearance over 3D geometry and are read better through RGB on every metric (\eg, APD 43.5 \vs 36.3, rigidity 45.3 \vs 34.7), so we use the RGB read-out for the video-latent baseline in \cref{tab:kubric_compare}.
Geometric VGGT-$\Omega$ is read better directly on every metric except merging (\eg, APD 37.8 \vs 31.8, rigidity 44.5 \vs 34.2).
Semantic DINOv3 retains partial appearance and is mixed: the direct read-out is better in velocity and merging, and the RGB read-out is slightly better in tracking, collision, and rigidity.
Under either read-out, the Wan2.2 VAE keeps objects less rigid than DINOv3 (at best 45.3 \vs 53.1).

\begin{table}[h]
\centering
\caption{\textbf{Direct vs.\ RGB read-out of world-model rollouts on Kubric}. Direct: our 4D query decoder decodes the predicted latents. RGB: the latents are decoded to RGB, and the finetuned OpenD4RT tokenizer reads physics off the decoded video. Bold: the better read-out of each pair.}
\footnotesize
\setlength{\tabcolsep}{3.5pt}
\newcommand{\sect}[1]{\rowcolor{navyblue!5}\multicolumn{8}{l}{\textit{#1}} \\}
\vspace{-.5em}
\resizebox{0.6\columnwidth}{!}{%
\begin{tabular}{ll cccccc}
\toprule
& & Tracking & \multicolumn{2}{c}{Velocity} & Collision & \multicolumn{2}{c}{Integrity} \\
\cmidrule(lr){3-3}\cmidrule(lr){4-5}\cmidrule(lr){6-6}\cmidrule(lr){7-8}
Encoder & Read-out & APD$\uparrow$ & Dir.$\downarrow$ & $|\mathbf{a}{-}\mathbf{g}|\downarrow$ & ${\pm}1$\,\%$\uparrow$ & Rig.$_{23}\uparrow$ & Mrg.\,\%$\downarrow$ \\
\midrule
\sect{Frozen encoder}
DINOv3         & Direct & 39.8 & \textbf{15.3} & \textbf{3.11} & 70.0 & 53.1 & \textbf{1.86} \\
               & RGB    & \textbf{40.8} & 15.9 & 3.34 & \textbf{70.9} & \textbf{55.9} & 2.22 \\
VGGT-$\Omega$           & Direct & \textbf{37.8} & \textbf{15.4} & \textbf{2.27} & \textbf{72.2} & \textbf{44.5} & 2.36 \\
               & RGB    & 31.8 & 20.0 & 4.67 & 68.9 & 34.2 & \textbf{2.00} \\
Wan2.2 VAE     & Direct & 36.3 & 17.0 & 3.26 & 69.1 & 34.7 & 3.29 \\
               & RGB    & \textbf{43.5} & \textbf{13.9} & \textbf{3.04} & \textbf{70.4} & \textbf{45.3} & \textbf{2.96} \\
\bottomrule
\end{tabular}}
\label{tab:readout}
\vspace{-.8em}
\end{table}

\clearpage

\clearpage
\end{document}